\documentclass[10pt,letterpaper]{article}
\usepackage[T1]{fontenc}
\usepackage{lmodern}
\usepackage[margin=0.93in]{geometry}
\usepackage{microtype,amsmath,amssymb,amsthm,booktabs,graphicx,caption,adjustbox,array}
\usepackage[numbers,sort&compress]{natbib}
\usepackage[section]{placeins}
\usepackage[hidelinks]{hyperref}
\usepackage{float}
\newtheorem{theorem}{Theorem}
\newtheorem{proposition}[theorem]{Proposition}
\newtheorem{corollary}[theorem]{Corollary}
\title{Trajectory-Aware Precision Scheduling for FP4 Attention\\in Video Diffusion Transformers}
\newcommand{\TAPSFirstAuthor}{Jingru Li}
\newcommand{\TAPSSecondAuthor}{Zhi Chen}
\newcommand{\TAPSFirstEmail}{jrlees1996@gmail.com}
\newcommand{\TAPSSecondEmail}{cswccz@gmail.com}
\newcommand{\TAPSAffiliation}{Moore Threads AI}
\author{
  \TAPSFirstAuthor\ (\texttt{\TAPSFirstEmail})\\
  \TAPSSecondAuthor\ (\texttt{\TAPSSecondEmail})\\
  \TAPSAffiliation
}
\date{}
\hypersetup{pdftitle={Trajectory-Aware Precision Scheduling for FP4 Attention in Video Diffusion Transformers},pdfauthor={\TAPSFirstAuthor\space and \TAPSSecondAuthor}}
\begin{document}
\maketitle
\begin{abstract}
Under a fixed budget of higher-precision attention calls, which denoising steps should receive them? We introduce Trajectory-Aware Precision Scheduling (TAPS), a training-free method for FP4 attention in video diffusion transformers. An exact terminal-error decomposition and a state-conditioned propagation bound show that placements with the same immediate attention-error norm can leave different final latents: the relevant quantity is the projection of the schedule-induced displacement onto the anchor-to-reference direction after all later denoising updates. TAPS therefore completes denoising for each candidate, compares the final latent with a matched BF16 trajectory, and builds a two-stage schedule by freezing the first placement and selecting a downstream increment. The schedule is then shared across prompts. On 128 paired Wan2.1-1.3B inputs, TAPS-Plus recovers 77.0\% of the VBench Avg5 gap between an FP4 anchor and BF16 attention. At the same budget, scoring over completed trajectories lowers mean normalized terminal error from 0.2048 to 0.2023 relative to a one-transition baseline. The Wan2.1-1.3B schedule transfers to Wan2.1-14B, and independent construction on HunyuanVideo-1.5 raises Avg5 from 0.7707 to 0.7832.
\end{abstract}

\section{Introduction}

Video diffusion transformers process long spatiotemporal token sequences at every denoising step~\cite{ma2024latte,yang2024cogvideox,wan2025wan}. Attention accounts for a large share of their arithmetic and memory traffic, and FP4 kernels make this computation substantially cheaper~\cite{zhang2024sageattention,zhang2024sageattention2,zhang2025sageattention2pp,zhang2025sageattention3}. FP4 error, however, propagates through denoising and can degrade spatial structure, appearance consistency, and semantic detail. Under a fixed budget of higher-precision calls, the central question is therefore where to place them along the denoising trajectory.

Our experiments use an FP4 anchor that applies FP4 to all but the first attention block, keeps the first block in an 8-bit tier, and uses BF16 attention at the beginning and end of denoising. TAPS upgrades selected middle-region executions from FP4 to the 8-bit tier. The boundary segments and the first-block assignment are shared by every candidate.

Post-training diffusion quantization adapts calibration and reconstruction to timestep-dependent distributions~\cite{li2023qdiffusion,huang2023tfmqdm,shang2023ptq4dm,he2023ptqd}. Recent methods also schedule precision across denoising steps~\cite{zhang2026adatsq,lewandowski2026tmpdiff,su2026sixbitdiffusion} or train attention layers for FP4 inference~\cite{zhang2026attnqat}. These methods leave the placement of a fixed number of upgraded attention calls unresolved. An FP4 update changes the latent passed to the next step, so later updates may amplify, attenuate, or redirect the accumulated error. Placement is therefore a trajectory-level decision: a position is valuable when its schedule-induced displacement points toward the BF16 reference, not when its immediate attention output is closest to BF16.

\begin{figure}[!htbp]
  \centering
\includegraphics[width=0.98\linewidth,alt={Attention precision assignments for the FP4 anchor, TAPS-Lite, TAPS-Plus, and the one-transition baseline across 50 denoising steps.}]{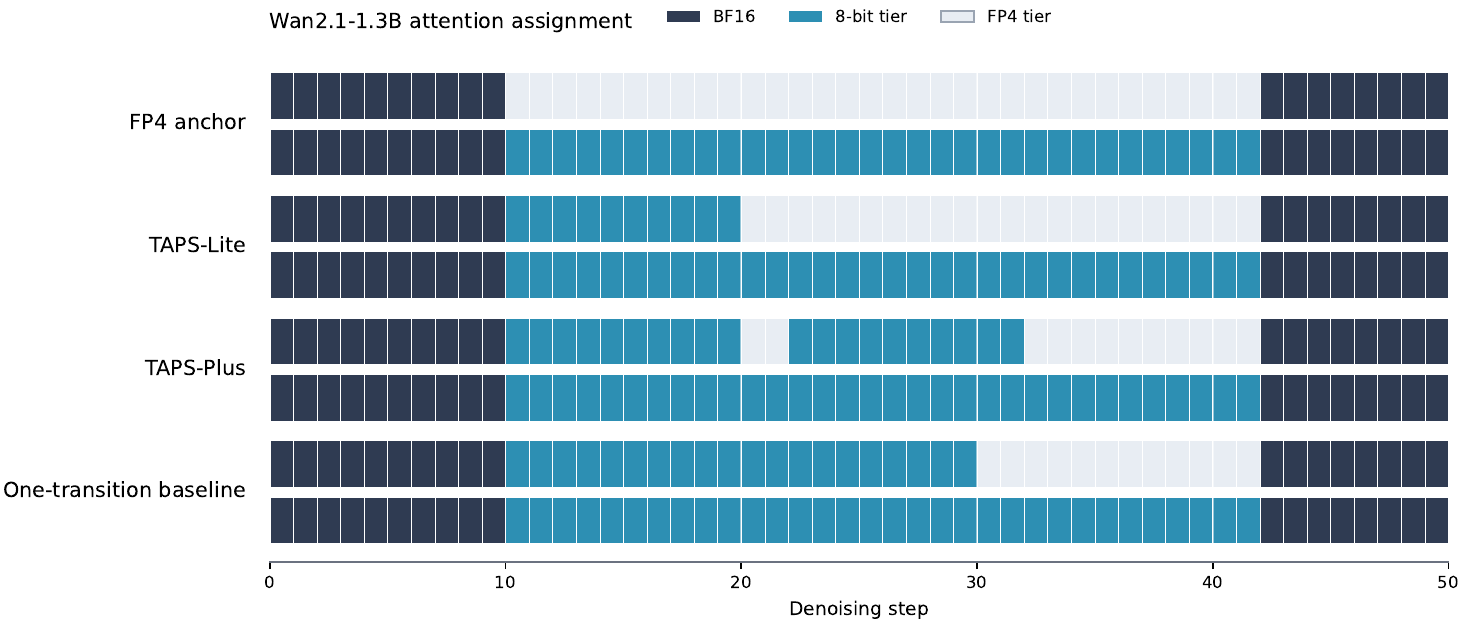}
  \caption{Executed attention assignments across the 50 Wan denoising steps. Each column is one step; the lower strip in each pair represents 29 identically routed blocks. All 30 blocks use BF16 at the two boundaries. In the middle region, block 0 uses the 8-bit tier (INT8 $QK^\top$, FP8 $PV$). Plus and the one-transition baseline upgrade the same number of execution--block positions and differ only at the edges of their second placements.}
  \label{fig:taps_overview}
\end{figure}

We introduce TAPS, a trajectory-level scheduler that solves this placement problem. TAPS constructs a schedule offline on a paired calibration set and freezes it for subsequent prompts. For each candidate placement, TAPS completes denoising and compares the final latent with a matched BF16 trajectory. At a larger budget, it fixes the selected first-stage placement as a prefix and evaluates every compatible downstream placement or stopping. The result is a two-stage schedule, TAPS-Plus; the first stage alone is TAPS-Lite. Contiguous placements define the candidate family and fix the allocation; the objective is the completed-trajectory error. Figure~\ref{fig:taps_overview} shows the resulting assignments: Lite and Plus share the first placement, Plus adds a downstream placement, and the one-transition baseline, which ranks each placement by its immediate stepwise error reduction, extends the first placement continuously. Because all rows share kernels, boundaries, and the block-0 assignment, Figure~\ref{fig:taps_overview} isolates placement as the only varied factor.

\newpage
Our contributions are fourfold:

\begin{itemize}
    \item \textbf{We formulate budgeted precision placement.} AVGBit maps a target budget to the total higher-precision interval length; on Wan2.1-1.3B, lengths 0, 10, and 20 correspond to AVGBit 4.1333, 4.9067, and 5.6800.
    \item \textbf{We establish a trajectory-error theory for attention quantization.} We derive an exact endpoint decomposition, an exact conditional error-reduction identity that yields the placement criterion, and a state-conditioned bound on error propagation through later denoising steps. The theory shows why equal immediate error norms can produce different terminal gains and why a placement must be scored after downstream updates.
    \item \textbf{We introduce nested fixed-prefix construction.} TAPS completes denoising for every first-stage candidate, fixes the selected placement, and evaluates every compatible second-stage placement or stopping at the larger budget, yielding TAPS-Lite and TAPS-Plus.
    \item \textbf{We validate across models and Linear backends.} TAPS-Plus recovers 77.0\% of the Avg5 gap to BF16 attention on Wan2.1-1.3B, while independent HunyuanVideo-1.5 construction raises Avg5 from $0.7707$ to $0.7832$. The frozen schedule transfers to Wan2.1-14B and composes with both tested Linear backends, remaining within 0.0073 Avg5 of the matched reference.
\end{itemize}

\section{Related Work}
\label{sec:related_work}

\paragraph{Diffusion quantization.}
Q-Diffusion calibrates per timestep~\cite{li2023qdiffusion}, and TFMQ-DM preserves temporal features during reconstruction~\cite{huang2023tfmqdm}. Other approaches calibrate on selected timesteps~\cite{shang2023ptq4dm,wang2023adpdm}, correct quantization error during sampling~\cite{he2023ptqd,yao2024tacdiffusion}, or fine-tune the quantized model by distillation~\cite{he2023efficientdm}. For DiTs, Q-DiT selects quantization group sizes~\cite{chen2024qdit}, ViDiT-Q combines smoothing with mixed precision~\cite{zhao2024viditq}, and DiRotQ rotates activations into a basis learned from calibration data~\cite{sharify2026dirotq}. TMPDiff assigns precision by timestep~\cite{lewandowski2026tmpdiff}. AdaTSQ and 6Bit-Diffusion vary layer precision during denoising~\cite{zhang2026adatsq,su2026sixbitdiffusion}. Q-DiT4SR schedules activation precision for super-resolution~\cite{zhang2026qdit4sr}, and DVD-Quant uses $\delta$-guided bit switching for video DiTs~\cite{li2025dvdquant}. TAPS introduces a distinct placement criterion: with fixed attention kernels and a fixed candidate family, it scores each placement by its paired terminal latent and optimizes the completed trajectory rather than immediate quantization error.

\paragraph{Low-precision attention.}
FP8 and microscaling formats support low-precision matrix products~\cite{micikevicius2022fp8,darvishrouhani2023microscaling}. INT-FlashAttention targets INT8 attention~\cite{chen2024intflashattention}, and our FP4 tier follows the microscaling design of SageAttention3~\cite{zhang2025sageattention3}. \textsc{Attn-QAT} trains attention for 4-bit inference~\cite{zhang2026attnqat}, while Full-Stack FP4 studies low-precision attention during language-model pretraining~\cite{ding2026fullstackfp4}. ThriftAttention computes selected query--key blocks in FP16 and the rest in FP4~\cite{sharratt2026thriftattention}. FPSAttention combines FP8 quantization with tile sparsity~\cite{liu2025fpsattention}, and LVSA uses block-sparse attention for long videos~\cite{glorian2026lvsa}. SageAttention2 exposes per-layer and per-timestep backend selection, and SageAttention3 recommends hybrid precision for video models~\cite{zhang2024sageattention2,zhang2025sageattention3}. TAPS operates at the scheduling level: it fixes the available kernels and evaluates a structured family of temporal placements under a matched budget using completed trajectories.

\section{Method}\label{sec:method}

TAPS introduces a completed-trajectory criterion for precision placement. It assigns FP4 or 8-bit attention at each denoising execution and Transformer block. We use \emph{placement} for a contiguous interval of executions applied to every schedulable block, and \emph{schedule} for the resulting execution--block precision assignment. The \emph{8-bit tier} uses INT8 $QK^\top$ and FP8 $PV$. An \emph{8-bit reference} assigns this tier to the entire allocation grid with the same BF16 boundaries.

At each of $K$ denoising executions, every one of the $M$ Transformer blocks uses the scheduled precision in each classifier-free guidance branch. All compared paths share the same prompt, initial noise, model, sampler, Linear backend, and other inference settings. The FP4 anchor uses FP4 on blocks $1,\ldots,M-1$, keeps block 0 in the 8-bit tier, and uses BF16 attention at executions $[0,10)\cup[42,50)$. Block 0 remains in the 8-bit tier because its output passes through every later block in the same execution; sharing this assignment also gives all candidates a common within-execution starting point. TAPS assigns precision only in $[10,42)$. A candidate schedule $\mathcal S$ assigns the 8-bit tier at selected middle-region executions; the reference path $T$ uses BF16 attention throughout.

Let $t_k$ be the sampler timestep at execution $k$. Let $\xi_k^{\mathcal S}=(x_{t_k}^{\mathcal S},h_k^{\mathcal S})$ denote the latent and sampler history entering that execution, and let $a_k^{\mathcal S}$ collect its blockwise backend choices. The update is
\begin{equation}
\xi_{k+1}^{\mathcal S}
=\Psi_{k,q}\!\left(\xi_k^{\mathcal S},a_k^{\mathcal S}\right).
\label{eq:precision-path-update}
\end{equation}
Quantization error can propagate across denoising steps~\cite{he2023ptqd,li2025ctec}. TAPS therefore completes denoising for each candidate and measures the final latent error.

\subsection{Trajectory objective}

Let $x_0=x_{t_K}$ be the clean latent after the final denoising step. For each paired unit, TAPS normalizes the residual between the candidate and the reference by the error already present in the FP4 anchor, then averages over a matched construction set $\mathcal C$:
\begin{equation}
\begin{aligned}
E_{0,i}(\mathcal S)
&=
\frac{\|x_{0,i}^{\mathcal S}-x_{0,i}^T\|_2^2}
     {\|x_{0,i}^F-x_{0,i}^T\|_2^2},\\
\widehat J_{\mathcal C}(\mathcal S)
&=
\frac{1}{|\mathcal C|}
\sum_{i\in\mathcal C}E_{0,i}(\mathcal S).
\end{aligned}
\label{eq:endpoint-residual-objective}
\end{equation}
We write $\bar E_0=\widehat J_{\mathcal C}$. Per-unit normalization prevents prompts with larger anchor--reference separation from dominating by scale alone. Schedule construction uses $\bar E_0$; the selected placements are then frozen for decoded evaluation.

\subsection{Budget-to-placement construction}

AVGBit $\bar B$ is the average assigned bitwidth, 4 or 8, on the $K\times M$ allocation grid before applying the shared BF16 boundaries. It includes the fixed 8-bit block-0 assignment. AVGBit is an allocation metric; the executed mix is reported in Appendix~A, and kernel and deployment checks are in Appendix~G.

Let $\mathcal U(\mathcal S)$ be the set of middle-region executions assigned to the 8-bit tier, and let $\ell(\mathcal S)=|\mathcal U(\mathcal S)|$ count them once. With $H$ placement-eligible executions, define
\begin{equation}
B_0=4+\frac{4}{M},\qquad
\alpha=\frac{4(M-1)}{KM}.
\label{eq:avgbit-coordinates}
\end{equation}
The FP4 grid and fixed block-0 assignment contribute $B_0$; each activated execution upgrades the other $M-1$ blocks and adds $\alpha$. Hence
\begin{equation}
\begin{aligned}
\bar B(\mathcal S)&=B_0+\alpha\ell(\mathcal S),\\
L_{\mathrm{cap}}(\bar B)&=
\min\!\left\{H,\left\lfloor\frac{\bar B-B_0}{\alpha}\right\rfloor\right\}.
\end{aligned}
\label{eq:avgbit}
\end{equation}
For Wan2.1-1.3B, $(K,M,H)=(50,30,32)$, and declared lengths $L=0,10,20$ give $\bar B=4.1333,4.9067,5.6800$. The 8-bit reference sets the entire grid to the 8-bit tier with $\bar B=8$.

For successive allocations $\bar B_1<\bar B_2$, the first stage receives $L_1=L_{\mathrm{cap}}(\bar B_1)$ and the second receives $L_2=L_{\mathrm{cap}}(\bar B_2)-L_{\mathrm{cap}}(\bar B_1)$. The reported Lite and Plus schedules use total lengths 10 and 20. Stopping preserves the smaller allocation, so the larger AVGBit is a cap rather than a mandatory allocation.

TAPS restricts candidates to contiguous placements inside $[a,b)=[10,42)$. The first-stage placement is retained unchanged; the additional budget goes to a downstream, nonoverlapping second placement. Each placement is contiguous, but the full two-stage schedule need not be. The two stages use disjoint construction sets $\mathcal P_1$ and $\mathcal P_2$.

\paragraph{First stage.}
Every legal start produces a length-$L_1$ candidate with the same AVGBit:
\begin{equation}
\begin{aligned}
\Omega_1(L_1)
&=\bigl\{[s,s+L_1):s\in\mathbb Z\cap[a,b-L_1]\bigr\},\\
W_1^*&\in
\operatorname*{arg\,min}_{W\in\Omega_1(L_1)}
\widehat J_{\mathcal P_1}(\{W\}).
\end{aligned}
\label{eq:first-window-optimization}
\end{equation}
All members of $\Omega_1$ have the same length and cover all schedulable blocks, so score differences isolate temporal placement.

\paragraph{Second stage.}
With $W_1^*$ fixed, the larger budget allocates only $L_2$ additional executions. On $\mathcal P_2$, the legal downstream family is
\begin{equation}
\begin{aligned}
\Omega_2(W_1^*,L_2)
&=\{\varnothing\}\cup\bigl\{[s,s+L_2):\\
&\qquad s\in\mathbb Z\cap
[\operatorname{end}(W_1^*),b-L_2]\bigr\}.
\end{aligned}
\label{eq:conditional-window-family}
\end{equation}
Write this family as $\Omega_2$ and $\widehat J_2=\widehat J_{\mathcal P_2}$. Let $\mathcal S_1=\{W_1^*\}$, $\mathcal S_2(\varnothing)=\mathcal S_1$, and $\mathcal S_2(W)=\mathcal S_1\cup\{W\}$. The stopping action retains the one-stage schedule and has zero conditional gain. Every nonempty candidate uses the full additional budget and is scored with the same prefix:
\begin{equation}
\begin{aligned}
\widehat G_2(W\mid W_1^*)
&=\widehat J_2(\mathcal S_1)-\widehat J_2(\mathcal S_2(W)),\\
W_2^*&\in\operatorname*{arg\,max}_{W\in\Omega_2}
\widehat G_2(W\mid W_1^*).
\end{aligned}
\label{eq:conditional-window-optimization}
\end{equation}

Stage 1 scores $23\times16$ candidate trajectories. Stage 2 scores $13\times16$ new placements and 16 stopping endpoints; the independent length-15 construction adds $18\times16$ candidates. At inference, each step and block reads its precision from the frozen schedule. Appendix~\ref{app:schedule-construction} gives construction details and stability checks.

\section{Trajectory-Error Theory}
\label{sec:theory}

We establish a trajectory-error theory with three parts: an exact endpoint decomposition, an exact conditional-gain identity, and a state-conditioned propagation bound that conditions on the realized sampler state. Together they identify the quantity a placement changes, define the selection criterion, and bound propagation through later denoising steps. Suppress sample indices and let $d_{t_k}=x_{t_k}^T-x_{t_k}^F$ be the anchor-to-reference displacement and $r_{t_k}^{\mathcal S}=x_{t_k}^{\mathcal S}-x_{t_k}^F$ the schedule-induced displacement. For $\|d_{t_k}\|_2>0$, define
\begin{equation}
\begin{aligned}
\rho_{t_k}
&=\frac{\langle r_{t_k}^{\mathcal S},d_{t_k}\rangle}{\|d_{t_k}\|_2^2},\\
r_{\perp,t_k}
&=r_{t_k}^{\mathcal S}-\rho_{t_k}d_{t_k},\\
\eta_{t_k}&=\frac{\|r_{\perp,t_k}\|_2}{\|d_{t_k}\|_2}.
\end{aligned}
\label{eq:repair-projection-coefficients}
\end{equation}
At $k=K$, restoring sample index $i$ gives the exact identity
\begin{equation}
\begin{aligned}
E_{0,i}(\mathcal S)&=(1-R_{0,i})^2+\eta_{0,i}^2,\\
R_{0,i}&:=\rho_{0,i}.
\end{aligned}
\label{eq:endpoint-repair-geometry}
\end{equation}
Here $R_{0,i}$ measures recovery along the anchor--reference direction and $\eta_{0,i}$ measures orthogonal displacement. Equation~\eqref{eq:endpoint-repair-geometry} is exact, not a first-order approximation: it separates the part of the schedule-induced displacement that returns toward BF16 from the part orthogonal to the anchor--reference direction. A placement can lower immediate attention error while increasing $\eta_{0,i}$, and the terminal objective records that difference.

For an existing schedule $\mathcal S$ and conditional action $\mathcal A$, define
\begin{equation}
v_{0,i}^{\mathcal S}=x_{0,i}^{T}-x_{0,i}^{\mathcal S},\qquad
u_{0,i}^{\mathcal A\mid\mathcal S}
=x_{0,i}^{\mathcal S\cup\mathcal A}-x_{0,i}^{\mathcal S}.
\label{eq:conditional-endpoint-vectors}
\end{equation}

\begin{proposition}[Exact Conditional Error Reduction]
\label{prop:exact-conditional-gain}
For any valid paired unit $i$, adding $\mathcal A$ to $\mathcal S$ gives
\begin{equation}
\begin{aligned}
&E_{0,i}(\mathcal S)-E_{0,i}(\mathcal S\cup\mathcal A)\\
&=\frac{2\langle v_{0,i}^{\mathcal S},
u_{0,i}^{\mathcal A\mid\mathcal S}\rangle
-\|u_{0,i}^{\mathcal A\mid\mathcal S}\|_2^2}
{\|x_{0,i}^{F}-x_{0,i}^{T}\|_2^2}.
\end{aligned}
\label{eq:exact-conditional-endpoint-gain}
\end{equation}
Consequently, the action improves unit $i$ exactly when
$2\langle v_{0,i}^{\mathcal S},
u_{0,i}^{\mathcal A\mid\mathcal S}\rangle>
\|u_{0,i}^{\mathcal A\mid\mathcal S}\|_2^2$.
\end{proposition}
Thus aligned displacement is rewarded, while overshoot and orthogonal motion are penalized. Because this identity compares two completed trajectories, it is exact for the action actually taken. The sign test is the selection criterion: an action improves the endpoint exactly when twice its projected reduction exceeds the squared norm of its induced displacement. Averaging the reduction over a construction set defines $\widehat G_{\mathcal C}(\mathcal A\mid\mathcal S)$.

For propagation, let $e_{t_k}^{\mathcal S}=x_{t_k}^{\mathcal S}-x_{t_k}^T$ and $e_{t_k}^{F}=x_{t_k}^{F}-x_{t_k}^T=-d_{t_k}$. Let $\epsilon_k^{\mathrm{state}}$ and $\epsilon_k^{\mathrm{prec}}$ denote sampler-state and precision residuals at the matched reference state, and set $\zeta_k=\epsilon_k^{\mathrm{state}}+\epsilon_k^{\mathrm{prec}}$; Appendix~\ref{app:theory} gives their state-conditioned definitions.

\begin{proposition}[State-Conditioned Error Propagation Bound]
\label{prop:local-trajectory-repair}
Suppose the scheduled transition, with its realized sampler state $h_k^{\mathcal S}$ held fixed, is $C_k$-Lipschitz between $x_{t_k}^{\mathcal S}$ and $x_{t_k}^{T}$ on the segment connecting them, where $C_k\ge0$. Then
\begin{equation}
\|e_{t_{k+1}}^{\mathcal S}\|_2
\le C_k\|e_{t_k}^{\mathcal S}\|_2+\zeta_k.
\label{eq:local-trajectory-repair-bound}
\end{equation}
When $\|d_{t_k}\|_2>0$, the propagated term has the exact geometric form
\begin{equation}
\|e_{t_k}^{\mathcal S}\|_2
=\sqrt{(1-\rho_{t_k})^2+\eta_{t_k}^2}\,
\|e_{t_k}^F\|_2.
\label{eq:local-trajectory-repair-geometry}
\end{equation}
The bound separates accumulated state error, sampler-state residual, and precision residual. It establishes why immediate attention error is insufficient: the same action has different downstream consequences under different prefixes.
\end{proposition}

The theory yields three falsifiable predictions. First, actions with the same immediate attention-error norm can have different terminal gains because the exact reduction depends on the signed projection of the action-induced displacement; orthogonal motion is penalized. Second, the propagation bound depends on the realized sampler state and precision residuals, so the effect of a placement is defined relative to the prefix that produced its state. Third, latent repair and decoded quality are distinct: the bound governs latent error, while the decoder determines how that error appears in video quality.

These predictions organize the experiments. Figure~\ref{fig:window-placement-landscapes} varies placement at a matched allocation and includes a stopping action; Figure~\ref{fig:paired-avg5-ci} checks whether the gain ordering across AVGBit repeats on Wan2.1-14B and HunyuanVideo-1.5; Figures~\ref{fig:main-local-detail-recovery} and~\ref{fig:intervention}, together with the BF16-free audit, test the separation between latent repair and decoded quality.

\begin{figure}[H]
  \centering
  \includegraphics[width=0.92\textwidth,alt={Three-panel diagram of the terminal-error decomposition, state-conditioned propagation bound, and conditional-gain placement rule.}]{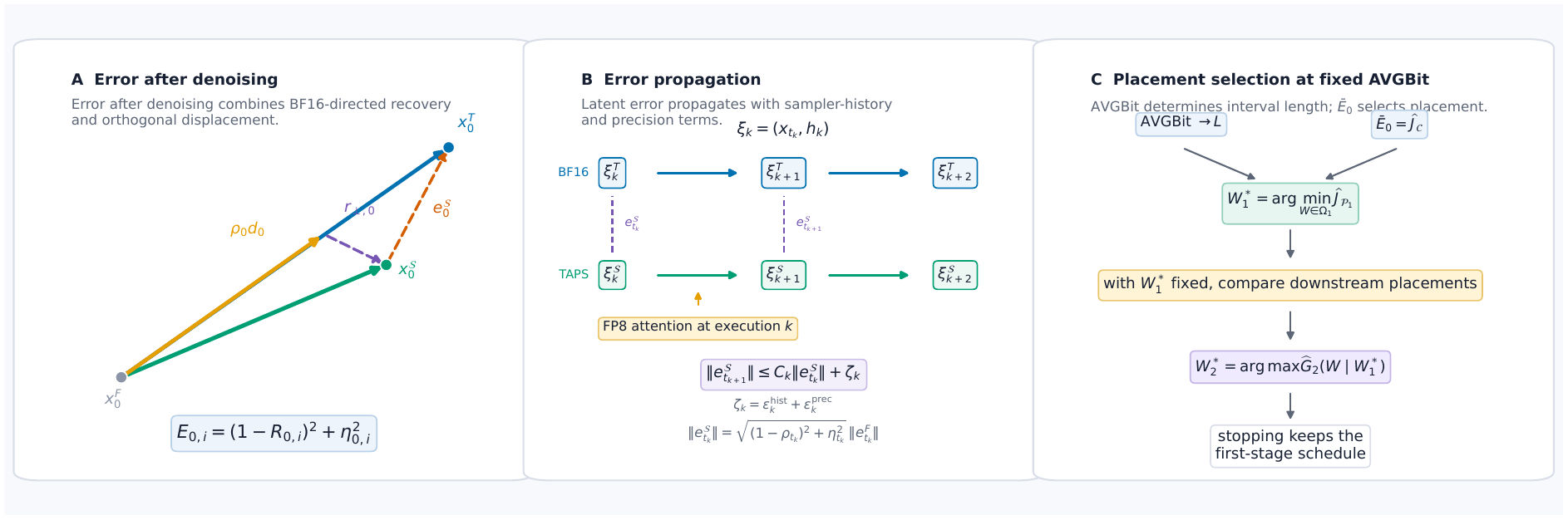}
  \caption{Theory of TAPS. (A) Exact endpoint decomposition: terminal error separates recovery along the anchor-to-reference direction from orthogonal displacement. (B) State-conditioned propagation bound: latent error propagates with sampler-state and precision residuals. (C) Placement rule: the conditional-gain identity selects a first-stage placement and then a second-stage placement or stopping under the budget.}
  \label{fig:trajectory-theory}
\end{figure}

Iterating from boundary $m$, with $A_{u:v}=\prod_{r=u}^{v-1}C_r$ and $A_{v:v}=1$, gives the sufficient condition
\begin{equation}
\begin{aligned}
\mathcal U_m
&:=A_{m:K}\|e_{t_m}^{\mathcal S}\|_2
+\sum_{j=m}^{K-1}A_{j+1:K}\zeta_j,\\
\|e_0^{\mathcal S}\|_2
&\le\mathcal U_m,\qquad \mathcal U_m\le\kappa\|e_0^F\|_2\\
&\Longrightarrow E_0(\mathcal S)\le\kappa^2<1
\end{aligned}
\label{eq:window-endpoint-bound}
\end{equation}
for $0\le\kappa<1$ and $\|e_0^F\|_2>0$. Figure~\ref{fig:trajectory-theory} presents the three components of the theory: panel (A) corresponds to the exact identity in Eq.~\eqref{eq:endpoint-repair-geometry}, panel (B) to Proposition~\ref{prop:local-trajectory-repair}, and panel (C) to the conditional-gain rule in Eq.~\eqref{eq:conditional-window-optimization}. Appendix~B gives the derivations; Appendix~D reports matched-state and intervention evidence.

\section{Experiments}\label{sec:experiments}

\paragraph{Protocol.}
For Wan2.1~\cite{wan2025wan}, we construct schedules on two disjoint sets of 16 inputs and evaluate them on 128 prompt--seed pairs. We use 32 pairs for HunyuanVideo-1.5~\cite{hunyuanvideo2025} and for each quantized Linear comparison. Each pair shares the prompt, initial noise, and sampler. Avg5 is the mean of five VBench~\cite{huang2023vbench} dimensions: subject consistency, background consistency, motion smoothness, aesthetic quality, and imaging quality. The remaining VBench dimensions are reported in Appendix~\ref{app:decoded-results}. Appendix~\ref{app:protocol} gives splits and confidence intervals.

\subsection{Construction and comparisons}

\begin{table}[!htbp]
\centering
\small
\setlength{\tabcolsep}{1.5pt}
\begin{adjustbox}{max width=\linewidth}\begin{tabular}{@{}llcc@{}}
\toprule
Outcome & Placement & AVGBit & $\bar E_0\downarrow$ \\
\midrule
\multicolumn{4}{@{}l}{\textit{$\mathcal P_1$: first-stage construction}} \\
Selected $W_1$ & $[10,20)$ & 4.9067 & \textbf{0.5202} \\
Best random non-contig. & exec. indices & 4.9067 & 0.6013 \\
\midrule
Selected $L{=}15$ & $[10,25)$ & 5.2933 & \textbf{0.3616} \\
Best random non-contig. & exec. indices & 5.2933 & 0.4221 \\
\midrule
\multicolumn{4}{@{}l}{\textit{$\mathcal P_2$: second-stage construction with fixed $W_1$}} \\
Selected $W_2$ & $+[22,32)$ & 5.6800 & \textbf{0.2126} \\
Runner-up $W_2$ & $+[23,33)$ & 5.6800 & 0.2130 \\
Stop after $W_1$ & $\varnothing$ & 4.9067 & 0.5138 \\
\bottomrule
\end{tabular}\end{adjustbox}
\caption{Placement construction on two disjoint 16-unit Wan2.1-1.3B panels.
Bold marks the selected placement at each nonempty allocation.}
\label{tab:compact_window_construction}
\end{table}

\begin{figure}[H]
    \centering
    \includegraphics[width=0.8\textwidth,alt={Two panels showing mean normalized terminal error versus first-stage and conditional second-stage placement starts.}]{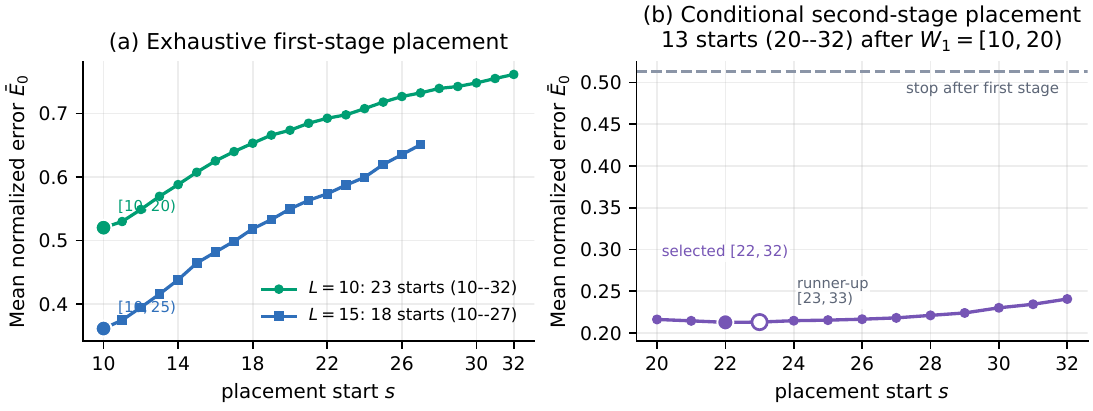}
    \caption{Exhaustive Wan2.1-1.3B placement evaluation ($N=16$ per stage): (A) 23 length-10 and 18 length-15 first-stage placements; (B) 13 length-10 downstream placements plus stopping with $W_1=[10,20)$ fixed. Filled and hollow markers indicate the selected and runner-up placements; the dashed line indicates stopping.}
    \label{fig:window-placement-landscapes}
\end{figure}

Table~\ref{tab:compact_window_construction} reports the construction and gives exact scores. At matched AVGBit, the selected length-10 and length-15 placements lower $\bar E_0$ by 13.5\% and 14.3\%, respectively, relative to the best of three random non-contiguous schedules. After $W_1$ is fixed, the selected second placement lowers $\bar E_0$ by 58.6\% relative to stopping. Bootstrap reranking selects $W_1=[10,20)$ in $96.03\%$ of samples, and all 16 leave-one-out fits agree.
Figure~\ref{fig:window-placement-landscapes} shows the full placement landscape. In panel (A), the monotone increase in $\bar E_0$ with the start index is the fixed-budget placement dependence: all candidates have the same length and cover all schedulable blocks, so they differ only in where the schedule-induced displacement occurs along the trajectory. In panel (B), the selected and runner-up placements differ by $0.0004$ in $\bar E_0$, while stopping is $0.3012$ above the selected value, giving a flat basin and a clear separation from stopping, matching the ordering of the conditional-gain criterion.

\begin{figure}[H]
    \centering
    \includegraphics[width=0.85\textwidth,alt={Avg5 gain over the FP4 anchor versus AVGBit for Wan2.1-1.3B, Wan2.1-14B, and HunyuanVideo-1.5 with confidence intervals.}]{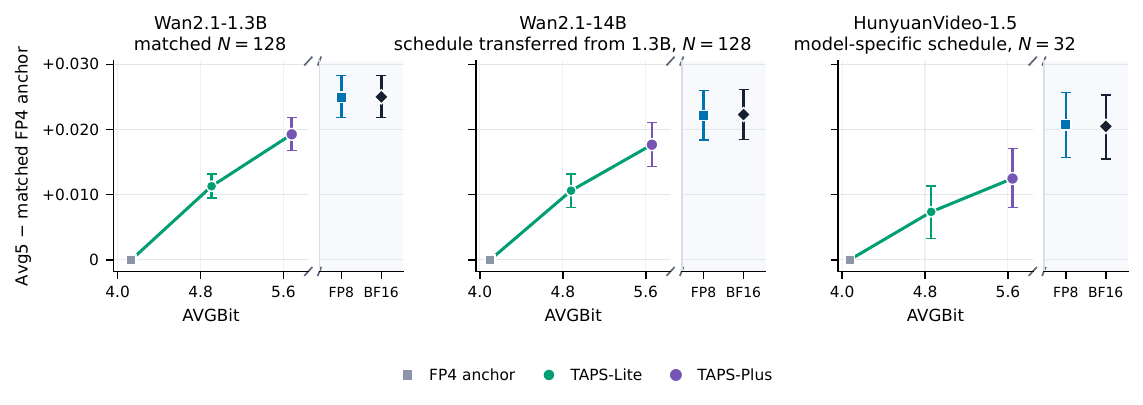}
    \input{Figures/fig_paired_avg5_ci_caption}
    \label{fig:paired-avg5-ci}
\end{figure}

\begin{table}[H]
\centering
\small
\renewcommand{\arraystretch}{1.06}
\setlength{\tabcolsep}{4pt}
\begin{tabular*}{\linewidth}{@{\extracolsep{\fill}}lcc@{}}
\toprule
schedule & AVGBit & Avg5 \\
\midrule
TAPS-Lite $[10,20)$ & 4.9067 & 0.8202 \\
Lite $+$ blocks 1--3 $[20,30)$ & 4.9867 & 0.8208 \\
\midrule
Shifted $W_1$ $[15,25)$ & 4.9067 & \textbf{0.8238} \\
Early placement $[7,17)$ & 4.9067 & 0.8204 \\
Uniform $\{0,5,\ldots,45\}$ & 4.9067 & 0.8192 \\
Shifted $W_2$ $[10,20)+[25,35)$ & 5.6800 & 0.8296 \\
Downstream $[10,20)+[21,31)$ & 5.6800 & \textbf{0.8320} \\
\bottomrule
\end{tabular*}
\caption{Wan2.1-1.3B matched comparisons ($N=128$). Of the ten allocated steps, $[7,17)$ and the uniform schedule each upgrade seven after the BF16 segments are applied. Both $[10,20)$ and $[15,25)$ upgrade ten.}
\label{tab:main_comparisons}
\end{table}

Figure~\ref{fig:paired-avg5-ci} reports the Avg5 gain over the FP4 anchor. Lite raises Avg5 by $+0.0113$, $+0.0106$, and $+0.0074$ on 1.3B, 14B, and Hunyuan, respectively, and Plus adds a further $+0.0079$, $+0.0071$, and $+0.0051$. The same ordering appears on the 1.3B construction, the 14B transfer, and the Hunyuan reconstruction, consistent with state-conditioned propagation: the gain follows where the upgrade lies on the trajectory rather than a model-specific calibration. Table~\ref{tab:main_comparisons} reports shifted-placement and early-depth comparisons; Appendix~\ref{app:decoded-results} gives paired intervals.

\subsection{Decoded recovery and baseline}

\begin{table}[H]
\centering
\small
\renewcommand{\arraystretch}{1.06}
\setlength{\tabcolsep}{4pt}
\begin{tabular*}{\linewidth}{@{\extracolsep{\fill}}llccc@{}}
\toprule
schedule & placement & AVGBit & $\bar E_0\downarrow$ & Avg5 \\
\midrule
FP4 anchor & -- & 4.1333 & 1.0000 & 0.8089 \\
TAPS-Lite & $[10,20)$ & 4.9067 & 0.4896 & 0.8202 \\
One-transition baseline & $[10,30)$ & 5.6800 & 0.2048 & 0.8281 \\
TAPS-Plus & $[10,20)+[22,32)$ & 5.6800 & 0.2023 & 0.8281 \\
8-bit reference & -- & 8.0000 & -- & 0.8338 \\
BF16 attention & -- & Ref. & 0.0000 & 0.8339 \\
\bottomrule
\end{tabular*}
\caption{Wan2.1-1.3B results on 128 matched inputs.}
\label{tab:main_primary_results}
\end{table}

\begin{figure}[!htbp]
    \centering
    \includegraphics[width=0.90\textwidth,alt={Matched video crops comparing FP4 anchor, TAPS-Lite, one-transition baseline, TAPS-Plus, and BF16 attention for two examples.}]{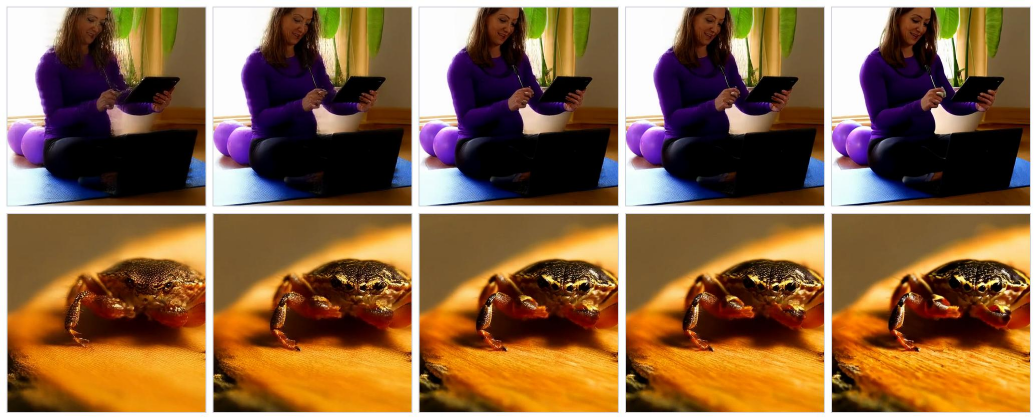}
    \input{Figures/fig_main_local_detail_recovery_caption}
    \label{fig:main-local-detail-recovery}
\end{figure}

\begingroup
\setlength{\emergencystretch}{3em}
\begin{samepage}
On 128 matched Wan2.1-1.3B inputs, Plus raises Avg5 by 0.019255 (paired 95\% bootstrap interval $[0.016795,0.021791]$) over the FP4 anchor, recovering 77.0\% of the gap to BF16 attention.

The one-transition baseline ranks placements by the sum of stepwise changes in squared error from FP4 to the 8-bit tier, averaged over calibration inputs. Both methods select $[10,20)$ first; the baseline appends $[20,30)$, while TAPS appends $[22,32)$. At the same allocation, Plus lowers $\bar E_0$ by 0.002505 ($[0.000199,0.004894]$). The Avg5 difference is $+0.000036$ ($[-0.000408,0.000507]$). Plus matches the baseline's Avg5 on this panel while retaining the lower terminal error that the construction optimizes.

A neighboring placement $[10,20)+[21,31)$ reaches 0.8320 Avg5 versus 0.8281 for Plus, while Plus retains the lower $\bar E_0$; Appendix~\ref{app:decoded-results} gives the paired interval. Figure~\ref{fig:main-local-detail-recovery} shows the corresponding visual effect: the first row recovers fine detail that FP4 loses, moving closer to BF16, while the second shows a decoded tie between the two schedules when their terminal displacements are close.
\end{samepage}
\endgroup

Reusing the frozen Plus placements with FP8 or NVFP4 Linear remains within 0.0041--0.0073 Avg5 of BF16 attention across four model--backend panels (Appendix~\ref{app:linear-plugin}).

\subsection{Scale transfer and cross-architecture construction}

\begin{table}[H]
\centering
\small
\renewcommand{\arraystretch}{1.08}
\setlength{\tabcolsep}{4pt}
\begin{tabular*}{\linewidth}{@{\extracolsep{\fill}}llccc@{}}
\toprule
schedule & placement & AVGBit & $\bar E_0\downarrow$ & Avg5 \\
\midrule
\multicolumn{5}{@{}l}{\textit{Wan2.1-14B --- frozen 1.3B schedule, $N=128$}} \\
\addlinespace[2pt]
FP4 anchor & -- & 4.1000 & 1.0000 & 0.8193 \\
TAPS-Lite & $[10,20)$ & 4.8800 & 0.4081 & 0.8299 \\
TAPS-Plus (reused) & $[10,20)+[22,32)$ & 5.6600 & 0.1721 & 0.8370 \\
8-bit reference & -- & 8.0000 & -- & 0.8415 \\
BF16 attention & -- & Ref. & 0.0000 & 0.8416 \\
\midrule
\multicolumn{5}{@{}l}{\textit{HunyuanVideo-1.5 --- architecture-specific construction, $N=32$}} \\
\addlinespace[2pt]
FP4 anchor & -- & 4.0741 & 1.0000 & 0.7707 \\
TAPS-Lite & $[10,20)$ & 4.8593 & 0.4173 & 0.7781 \\
TAPS-Plus (Hunyuan) & $[10,20)+[21,31)$ & 5.6444 & 0.2327 & 0.7832 \\
8-bit reference & -- & 8.0000 & 0.1505 & 0.7914 \\
BF16 attention & -- & Ref. & 0.0000 & 0.7912 \\
\bottomrule
\end{tabular*}
\caption{Cross-model matched results. Wan2.1-14B reuses the frozen 1.3B schedule ($N=128$); HunyuanVideo-1.5 constructs its own schedule ($N=32$). A dash marks an unreported $\bar E_0$; the 8-bit reference uses the 8-bit grid.}
\label{tab:main_generalization_results}
\end{table}

Across seeds 11 and 99, Lite and Plus both improve $\bar E_0$ and Avg5 over the FP4 anchor. Transferring $[10,20)+[22,32)$ to Wan2.1-14B yields $\bar E_0=0.1721$ and Avg5 $0.8370$ on 128 units; the second stage lowers $\bar E_0$ by $0.2360$ and raises Avg5 by $0.0071$ from Lite. The transferred schedule recovers 79.4\% of the 14B Avg5 gap between the FP4 anchor and BF16 attention. Appendix~\ref{app:decoded-results} reports seed-wise intervals and equal-allocation comparisons.

\begin{samepage}
On HunyuanVideo-1.5, architecture-specific construction selects $[10,20)+[21,31)$, whose independent 32-unit results appear in Table~\ref{tab:main_generalization_results}. A second prompt-disjoint construction recovers $W_1=[10,20)$ and selects a downstream placement with a shifted boundary (Appendix~\ref{app:schedule-construction}). TAPS-Plus raises Avg5 from $0.7707$ to $0.7832$ relative to the FP4 anchor.
\end{samepage}

\subsection{Mechanism}

\begin{figure}[H]
\centering
\includegraphics[width=.9\linewidth,alt={Paired Avg5 changes from latent replacement and history-only reset at denoising steps 20 and 30.}]{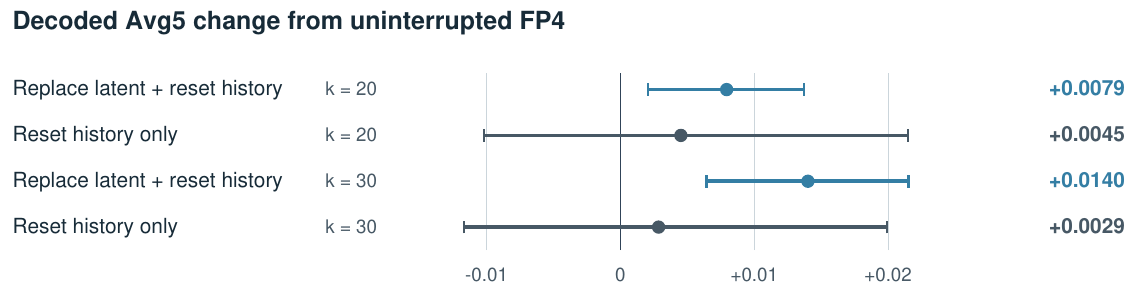}
\caption{State replacement at a denoising boundary. Points show paired mean Avg5 changes relative to uninterrupted FP4 for latent replacement and history-only reset at steps 20 and 30. Bars show 95\% paired prompt-bootstrap intervals.}
\label{fig:intervention}
\end{figure}

We interrupted a 16-input FP4 trajectory just before execution 20 or 30 and replaced the latent by its matched BF16 value. Resetting the UniPC~\cite{zhao2023unipc} history alone served as the matched comparison. Latent replacement raised Avg5 by $+0.0079$ and $+0.0140$ at steps 20 and 30, whereas history-only reset gave $+0.0045$ and $+0.0029$ with intervals spanning zero (Figure~\ref{fig:intervention} and Appendix~\ref{app:trajectory-evidence}). This isolates the latent-state term in the propagation bound: changing the state moves the decoded result, while resetting only sampler history does not.

A separate native-FP4 experiment applied equal-cost precision moves under different prefixes: the same move helped under some prefixes and hurt under others (Appendix~\ref{app:followup}).

A BF16-free audit provides a direct check of the third prediction. Its L20 schedule reduces terminal relative-L2 from 0.5030 to 0.2485 and raises Avg5 from 0.7805 to 0.8063; BF16 reaches 0.8424 and the FP8 reference 0.8419. The audit therefore separates a 50.6\% relative-L2 reduction from a $+0.0258$ Avg5 gain; the remaining 0.0361 Avg5 gap to BF16 reflects the part of the latent change that decoding does not convert into Avg5.

\section{Conclusion}
TAPS introduces a completed-trajectory criterion for FP4 attention placement and a trajectory-error theory comprising an exact endpoint decomposition, an exact conditional-gain identity, and a state-conditioned propagation bound. On Wan2.1-1.3B, Plus recovers 77.0\% of the Avg5 gap lost to the FP4 anchor and lowers terminal error relative to the one-transition baseline at matched Avg5. Wan2.1-14B reuses the frozen placements; HunyuanVideo-1.5 independently reconstructs the same first stage and a shifted downstream stage. Appendix~\ref{app:limitations} states the experimental scope.

\medskip
\noindent\textit{Generative AI assistance.} The authors used a text-to-text AI assistant to help draft, edit, and organize the manuscript, including technical exposition, and take responsibility for all technical content, experiments, citations, and claims.

\bibliographystyle{linked-plainnat}
\bibliography{references}
\clearpage
\appendix
\section{Experimental Protocol and Notation}
\label{app:protocol}

Paired runs share the model, Linear backend, sampler, prompt, seed, initial noise, and evaluator.

\subsection{Notation}

Table~\ref{tab:app_notation} summarizes the symbols used below.

\begin{table}[!htbp]
\centering
\small
\setlength{\tabcolsep}{4.0pt}
\caption{Notation used in the paper.}
\label{tab:app_notation}
\begin{adjustbox}{max width=\linewidth}\begin{tabular}{p{0.28\textwidth}p{0.63\textwidth}}
\toprule
Symbol & Definition \\
\midrule
$k,t_k,\ell$ & execution index, scheduler timestep, and attention-block index \\
$K,M,N$ & numbers of denoising executions, Transformer blocks, and paired
prompt--seed units \\
$q$ & fixed Linear backend and non-attention inference configuration \\
$\mathcal S=\{(W_j,g_j)\}_j$ & precision schedule comprising execution placements
and their block sets \\
$\mathcal A_+(\mathcal S)$ & additional 8-bit-position set excluding the
fixed 8-bit block-0 assignment \\
$\pi_{\mathcal S}(k,\ell)$ & attention precision at position $(k,\ell)$ \\
$x^F,x^T,x^{\mathcal S}$ & FP4 anchor, BF16-attention reference, and
scheduled path \\
$x_0=x_{t_K},\ t_K=0$ & clean latent after the final denoising step \\
$d=x^T-x^F$ & anchor-to-reference drift \\
$r^{\mathcal S}=x^{\mathcal S}-x^F$ & schedule-induced displacement \\
$R_{0,i},\eta_{0,i},E_{0,i}$ & per-unit reference-direction recovery coefficient,
normalized orthogonal displacement, and normalized squared terminal error \\
$\bar R_0,\bar E_0=\widehat J_{\mathcal C}$ & matched-set means of recovery and
normalized residual \\
$\mathcal P_1,\mathcal P_2$ & prompt-disjoint first- and second-stage
construction sets \\
$L,L_1,L_2$ & total, first, and incremental execution lengths for placements spanning all schedulable blocks \\
$W_1,W_2$ & sequential execution-index placements spanning all schedulable blocks \\
$g_{\mathrm{full}},g_{\mathrm{early}}$ & block sets: all $M-1$ schedulable blocks after the
fixed 8-bit block-0 assignment; requested blocks 0--3 with new positions on blocks 1--3 \\
$\bar B(\mathcal S),\bar B_j$ & AVGBit of a schedule and the prescribed
AVGBit levels \\
$\mathrm{Avg5},\mathrm{Avg6}$ & means of the five appearance/consistency VBench
dimensions and of those five plus Dynamic Degree \\
\bottomrule
\end{tabular}\end{adjustbox}
\end{table}

\subsection{Executed precision mix and AVGBit}

Wan2.1 and HunyuanVideo-1.5 use 50 denoising steps. All blocks use BF16 at steps 0--9 and 42--49. At steps 10--41 the anchor uses the 8-bit tier on block 0 and FP4 on the remaining blocks. A selected placement upgrades those remaining blocks. Table~\ref{tab:app_attention_route_composition} gives the resulting counts for Wan2.1-1.3B.

AVGBit is the average assigned bitwidth on the FP4/8-bit allocation
schedule map before the shared BF16 segments are applied:
\begin{equation}
\bar B(\mathcal S)
=4+\frac{4}{M}+\frac{4|\mathcal A_+(\mathcal S)|}{KM},
\label{eq:app_protocol_avgbit}
\end{equation}
where $\mathcal A_+$ is the de-duplicated set of 8-bit positions after removing
block 0, whose contribution is $4/M$. For 1.3B ($M=30$),
the FP4 anchor, first placement, length-15 placement, and two-stage allocations are
$4.1333$, $4.9067$, $5.2933$, and $5.6800$; the early-depth second-stage
reference is $4.9867$. For 14B ($M=40$), the corresponding anchor,
first-stage, and two-stage values are $4.1000$, $4.8800$, and $5.6600$.
For HunyuanVideo-1.5 ($M=54$), they are $4.0741$, $4.8593$, and $5.6444$;
its early-depth second-stage reference has AVGBit $4.9037$.

\begin{table}[!htbp]
\centering
\scriptsize
\setlength{\tabcolsep}{3.0pt}
\caption{Executed Wan2.1-1.3B attention precision mix after the shared BF16
segments are applied. Counts cover all $50\times30=1500$ execution--block positions;
percentages are shown in parentheses.}
\label{tab:app_attention_route_composition}
\begin{adjustbox}{max width=\linewidth}\begin{tabular}{lrrr}
\toprule
attention schedule & BF16 & 8-bit tier & FP4 tier \\
\midrule
FP4 anchor & 540 (36.0\%) & 32 (2.1\%) & 928 (61.9\%) \\
TAPS-Lite & 540 (36.0\%) & 322 (21.5\%) & 638 (42.5\%) \\
Length-15 placement & 540 (36.0\%) & 467 (31.1\%) & 493 (32.9\%) \\
TAPS-Plus & 540 (36.0\%) & 612 (40.8\%) & 348 (23.2\%) \\
8-bit reference & 540 (36.0\%) & 960 (64.0\%) & 0 (0.0\%) \\
\bottomrule
\end{tabular}\end{adjustbox}
\end{table}

\subsection{Matched construction and evaluation sets}

The two Wan calibration sets and the additional 32-input validation set have mutually disjoint prompt texts.
Table~\ref{tab:app_evaluation_sets} lists the construction, validation, transfer, and
backend-composition panels.

\begin{table}[!htbp]
\centering
\small
\setlength{\tabcolsep}{3.6pt}
\caption{Construction and evaluation sets. Selected placements are fixed before
decoded evaluation.}
\label{tab:app_evaluation_sets}
\begin{adjustbox}{max width=\linewidth}\begin{tabular}{>{\raggedright\arraybackslash}p{0.24\textwidth}>{\raggedright\arraybackslash}p{0.16\textwidth}r>{\raggedright\arraybackslash}p{0.43\textwidth}}
\toprule
Purpose & Model & Units & Use \\
\midrule
First-stage construction ($\mathcal P_1$) & Wan2.1-1.3B & 16 &
Enumerate 23 length-10 placements and 18 length-15 placements. \\
Second-stage construction ($\mathcal P_2$) & Wan2.1-1.3B & 16 &
With $W_1$ fixed, enumerate 13 downstream placements and stopping. \\
One-transition baseline replication & Wan2.1-1.3B & 16 &
Reapply the one-transition score to all 23 length-10 placements on an
independent prompt-disjoint panel. \\
Additional decoded evaluation & Wan2.1-1.3B & 32 &
Evaluate selected paths, neighboring placements, anchors, and the
length-15 path. \\
Main decoded evaluation & Wan2.1-1.3B & 128 &
Compare the FP4 anchor, TAPS-Lite, TAPS-Plus, the
one-transition contiguous baseline, and precision references. \\
Fixed-layout comparisons & Wan2.1-1.3B/14B & 128 each &
Evaluate the first-stage parent, early-depth extension, and single contiguous
placement spanning all schedulable blocks within each model. \\
Additional placement-rule comparisons & Wan2.1-1.3B/14B & 128 / 32 &
Evaluate temporal and dispersion alternatives in separate within-model sets. \\
Cross-scale schedule reuse & Wan2.1-14B & 128 &
Reuse the Wan2.1-1.3B placement without reselection. \\
HunyuanVideo schedule construction & HunyuanVideo-1.5 & 1 per search &
Select the architecture-specific schedule by complete $W_1$ and conditional $W_2$
searches on prompt-disjoint calibration trajectories. \\
Prompt-disjoint repeated construction & HunyuanVideo-1.5 & 1 per search &
Repeat both constructions on new calibration prompts to measure placement-selection
stability while retaining the original decoded schedule. \\
Independent architecture evaluation & HunyuanVideo-1.5 & 32 &
Evaluate the independently selected Hunyuan schedule on prompts disjoint from
both construction runs. \\
Linear-layer composition & Wan2.1-1.3B/14B & 32 per panel &
Pair BF16 attention and TAPS-Plus under each fixed FP8 or NVFP4 Linear backend. \\
\bottomrule
\end{tabular}\end{adjustbox}
\end{table}

\subsection{Generation configuration and reproducibility}

Wan2.1 generation uses 832$\times$480 resolution, 81 frames,
16-FPS encoding, guidance scale 5.0, 50 denoising executions, and a
\texttt{UniPCMultistepScheduler} with flow-prediction configuration.

HunyuanVideo-1.5 uses the official 480p text-to-video checkpoint at
848$\times$480 resolution, 121 frames, 24-FPS encoding, guidance scale 6.0,
shift 5.0, 50 denoising executions, and eight-way sequence parallelism. Prompt
rewriting, super-resolution, caching, and group offloading are disabled; model
offloading is shared across all compared paths.

Paired confidence intervals for the Wan primary table resample the matched unit, retaining all policies for that input in the same draw. The separate 32-input selected-schedule analysis uses 10,000 prompt-cluster bootstrap draws (seed 20260715) and centered maximum-deviation adjustment for its prespecified families of contrasts. The state-replacement analysis uses 10,000 paired prompt-bootstrap draws (seed 20260710).

Placement bounds use Wan router labels. The schedulable labels 10--41 correspond to scheduler callbacks 11--42.

One prompt text (main-panel unit 48, first-stage calibration prompt 74) occurs in both the 128-input evaluation (seed 42) and the first-stage calibration set (seed 20260714). Removing that unit leaves 127 inputs. In this sensitivity analysis, Plus minus the FP4 anchor is $+0.019314$ for Avg5. The corresponding Avg6 change is $+0.038405$. Against the one-transition baseline the difference is $-0.002536$ for $\bar E_0$ and $+0.000029$ for Avg5.

\section{Derivations for Trajectory-Error Theory}
\label{app:theory}

We use the assignments $\pi^F$, $\pi^T$, and $\pi_{\mathcal S}$ for the FP4 anchor, BF16 reference, and scheduled path, respectively. The non-attention configuration $q$ is fixed. The model prediction under assignment
$\pi$ is $D_{\theta,q}^{\pi}(x,t,c)$, with $D^T$ denoting the reference. Executions,
blocks, and schedulable middle executions are indexed by $\mathcal K=\{0,\ldots,K-1\}$,
$\mathcal L=\{0,\ldots,M-1\}$, and
$\mathcal K_{\mathrm{mid}}=\{10,\ldots,41\}$.
We suppress the unit index $i$ in the generic derivations and restore it for
the construction objective and reported geometry statistics.

\subsection{Error decomposition and trajectory geometry}

For an attention-precision assignment $\pi$, let $h_k^\pi$ contain every
transition-relevant multistep-sampler history tensor carried into execution
$k$, and let $a_k^\pi$ be the blockwise attention-backend assignment prescribed
by $\pi$ at that execution. Let $\Psi_{k,q}$ denote the corresponding
denoiser--sampler state transition. For any latent $x$ and auxiliary history
$h$, define
\begin{equation}
\Phi_{k,q}^{\pi,h}(x)
:=\operatorname{pr}_x\Psi_{k,q}\!\left((x,h),a_k^\pi\right),
\label{eq:app_counterfactual_transition}
\end{equation}
where $\operatorname{pr}_x$ selects the next-state latent component. The
realized path update is therefore
\begin{equation}
x_{t_{k+1}}^{\pi}
=\Phi_{k,q}^{\pi,h_k^\pi}(x_{t_k}^{\pi}).
\label{eq:app_transition}
\end{equation}
The superscript $h$ makes the path-specific scheduler history explicit, which
keeps the pathwise statement valid for multistep samplers such as UniPC.
At a fixed scheduler timestep, adding and subtracting the prediction of the
same attention-conditioned operator at the matched reference state gives
\begin{align}
&D_{\theta,q}^\pi(x_{t_k}^\pi,t_k,c)-D_{\theta,q}^T(x_{t_k}^T,t_k,c) \notag\\
&=D_{\theta,q}^\pi(x_{t_k}^\pi,t_k,c)-D_{\theta,q}^\pi(x_{t_k}^T,t_k,c)
 +D_{\theta,q}^\pi(x_{t_k}^T,t_k,c)-D_{\theta,q}^T(x_{t_k}^T,t_k,c).
\label{eq:app_prediction_decomposition}
\end{align}
The two terms measure the change in prediction due to the input state and the change due to precision at the same reference state, respectively.

Define
\begin{equation}
d_{t_k}=x_{t_k}^T-x_{t_k}^F,\qquad
r_{t_k}^{\mathcal S}=x_{t_k}^{\mathcal S}-x_{t_k}^F,
\label{eq:app_repair_vectors}
\end{equation}
and
\begin{equation}
e_{t_k}^{\mathcal S}=x_{t_k}^{\mathcal S}-x_{t_k}^T
=r_{t_k}^{\mathcal S}-d_{t_k},\qquad
e_{t_k}^F=-d_{t_k}.
\label{eq:app_error_identity}
\end{equation}
For $\|d_{t_k}\|_2>0$, use the exact orthogonal
decomposition
\begin{equation}
\begin{aligned}
\rho_{t_k}
&=\frac{\langle r_{t_k}^{\mathcal S},d_{t_k}\rangle}
        {\|d_{t_k}\|_2^2},\\
r_{\perp,t_k}
&=r_{t_k}^{\mathcal S}-\rho_{t_k}d_{t_k},\qquad
\langle r_{\perp,t_k},d_{t_k}\rangle=0,
\end{aligned}
\label{eq:app_orthogonal_decomposition}
\end{equation}
with
\begin{equation}
\eta_{t_k}=\frac{\|r_{\perp,t_k}\|_2}{\|d_{t_k}\|_2}.
\label{eq:app_eta}
\end{equation}
Equations~\ref{eq:app_error_identity}--\ref{eq:app_eta} give
\begin{align}
e_{t_k}^{\mathcal S}&=(\rho_{t_k}-1)d_{t_k}+r_{\perp,t_k},\label{eq:app_error_components}\\
\|e_{t_k}^{\mathcal S}\|_2
&=\sqrt{(1-\rho_{t_k})^2+\eta_{t_k}^2}\,\|e_{t_k}^F\|_2 \notag\\
&\le (|1-\rho_{t_k}|+\eta_{t_k})\|e_{t_k}^F\|_2.
\label{eq:app_error_geometry_bound}
\end{align}

\subsection{State-conditioned error propagation}

At the matched reference latent, define
\begin{align}
\epsilon_k^{\mathrm{state}}
&=\Bigl\|\Phi_{k,q}^{\pi_{\mathcal S},h_k^{\mathcal S}}(x_{t_k}^{T})
\notag\\[-2pt]
&\hspace{11mm}-\Phi_{k,q}^{\pi_{\mathcal S},h_k^{T}}(x_{t_k}^{T})\Bigr\|_2,
\label{eq:app_state_residual}\\
\epsilon_k^{\mathrm{prec}}
&=\Bigl\|\Phi_{k,q}^{\pi_{\mathcal S},h_k^{T}}(x_{t_k}^{T})
\notag\\[-2pt]
&\hspace{11mm}-\Phi_{k,q}^{\pi^T,h_k^{T}}(x_{t_k}^{T})\Bigr\|_2,
\label{eq:app_precision_residual}\\
\zeta_k&=\epsilon_k^{\mathrm{state}}+\epsilon_k^{\mathrm{prec}}.
\label{eq:app_combined_transition_residual}
\end{align}
The first residual isolates the realized sampler-state mismatch; the
second isolates the precision change at the matched reference latent and
sampler state.

\paragraph{Proof of Proposition~\ref{prop:local-trajectory-repair}.}
Assume the scheduled transition, with its realized sampler state
$h_k^{\mathcal S}$ held fixed, satisfies for some $C_k\ge0$
\begin{equation}
\|\Phi_{k,q}^{\pi_{\mathcal S},h_k^{\mathcal S}}(x_{t_k}^{\mathcal S})-
\Phi_{k,q}^{\pi_{\mathcal S},h_k^{\mathcal S}}(x_{t_k}^{T})\|_2
\le C_k\|x_{t_k}^{\mathcal S}-x_{t_k}^{T}\|_2.
\label{eq:app_pairwise_local_lipschitz}
\end{equation}
This follows, for example, if
$\Phi_{k,q}^{\pi_{\mathcal S},h_k^{\mathcal S}}$ is $C_k$-Lipschitz on a set
containing the line segment between the two latent states. Then
\begin{equation}
\|e_{t_{k+1}}^{\mathcal S}\|_2
\le C_k\|e_{t_k}^{\mathcal S}\|_2+\zeta_k.
\label{eq:app_local_bound}
\end{equation}
When $\|d_{t_k}\|_2>0$, the propagated term admits the exact geometric
expression and its triangle-inequality relaxation:
\begin{align}
\|e_{t_{k+1}}^{\mathcal S}\|_2
&\le C_k\sqrt{(1-\rho_{t_k})^2+\eta_{t_k}^2}\,
\|e_{t_k}^F\|_2+\zeta_k
\label{eq:app_local_bound_exact}\\
&\le C_k(|1-\rho_{t_k}|+\eta_{t_k})\|e_{t_k}^F\|_2+\zeta_k.
\label{eq:app_local_bound_linear}
\end{align}
From Eq.~\ref{eq:app_transition}, add and subtract the scheduled transition at
the reference latent under the scheduled history and then under the reference
history:
\begin{align}
e_{t_{k+1}}^{\mathcal S}
={}&\Phi_{k,q}^{\pi_{\mathcal S},h_k^{\mathcal S}}(x_{t_k}^{\mathcal S})
-\Phi_{k,q}^{\pi_{\mathcal S},h_k^{\mathcal S}}(x_{t_k}^{T}) \notag\\
&+\Phi_{k,q}^{\pi_{\mathcal S},h_k^{\mathcal S}}(x_{t_k}^{T})
-\Phi_{k,q}^{\pi_{\mathcal S},h_k^{T}}(x_{t_k}^{T}) \notag\\
&+\Phi_{k,q}^{\pi_{\mathcal S},h_k^{T}}(x_{t_k}^{T})
-\Phi_{k,q}^{\pi^T,h_k^T}(x_{t_k}^{T}).
\label{eq:app_proof_split}
\end{align}
The triangle inequality, Eq.~\ref{eq:app_pairwise_local_lipschitz}, and
Eqs.~\ref{eq:app_state_residual}--\ref{eq:app_combined_transition_residual}
give the first bound. When $\|d_{t_k}\|_2>0$, substituting
Eq.~\ref{eq:app_error_geometry_bound} gives the exact geometric expression and
the final bound. \hfill$\square$

\subsection{Propagation across multiple executions}

Suppose that for transitions
$j=m,\ldots,n-1$ along a fixed scheduled path, with $C_j\ge0$,
\begin{equation}
\|e_{t_{j+1}}^{\mathcal S}\|_2\le C_j\|e_{t_j}^{\mathcal S}\|_2+\zeta_j.
\label{eq:app_window_recurrence}
\end{equation}
Repeated substitution gives
\begin{equation}
\|e_{t_n}^{\mathcal S}\|_2
\le
\left(\prod_{j=m}^{n-1}C_j\right)\|e_{t_m}^{\mathcal S}\|_2
+
\sum_{i=m}^{n-1}
\left(\prod_{j=i+1}^{n-1}C_j\right)\zeta_i,
\label{eq:app_window_bound}
\end{equation}
where an empty product equals one. If the state at the placement boundary admits
the decomposition in Eq.~\ref{eq:app_orthogonal_decomposition}, then
\begin{align}
\|e_{t_n}^{\mathcal S}\|_2
\le{}&\left(\prod_{j=m}^{n-1}C_j\right)
\sqrt{(1-\rho_{t_m})^2+\eta_{t_m}^2}\,\|e_{t_m}^{F}\|_2 \notag\\
&+\sum_{i=m}^{n-1}
\left(\prod_{j=i+1}^{n-1}C_j\right)\zeta_i.
\label{eq:app_window_boundary_bound}
\end{align}
\begin{corollary}[Condition for reducing error after denoising]
\label{cor:app_window_endpoint_repair}
For a fixed schedule, suppose Eq.~\ref{eq:app_window_recurrence} holds with
$C_j\ge0$ for $j=m,\ldots,K-1$, and define
$A_{u:v}=\prod_{r=u}^{v-1}C_r$ with $A_{v:v}=1$. Then
\begin{equation}
\begin{aligned}
\mathcal U_m
&:=A_{m:K}\|e_{t_m}^{\mathcal S}\|_2
+\sum_{j=m}^{K-1}A_{j+1:K}\zeta_j,\\
\|e_0^{\mathcal S}\|_2&\le\mathcal U_m.
\end{aligned}
\label{eq:app_window_endpoint_bound}
\end{equation}
When $\|d_{t_m}\|_2>0$, substituting
Eq.~\ref{eq:app_error_geometry_bound} expresses the first term as
$A_{m:K}\sqrt{(1-\rho_{t_m})^2+\eta_{t_m}^2}\|e_{t_m}^F\|_2$.
If $\|e_0^F\|_2>0$ and
$\mathcal U_m\le\kappa\|e_0^F\|_2$ for some $0\le\kappa<1$, then
\begin{equation}
E_0(\mathcal S)
=\frac{\|e_0^{\mathcal S}\|_2^2}{\|e_0^F\|_2^2}
\le\kappa^2<1.
\label{eq:app_endpoint_sufficient_repair}
\end{equation}
\end{corollary}

\paragraph{Proof.}
Set $n=K$ in Eq.~\ref{eq:app_window_bound} and use the definition of
$A_{u:v}$. Dividing by $\|e_0^F\|_2$ and squaring proves the claim.
\hfill$\square$

\subsection{Normalized schedule objective and selection with a fixed prefix}

For paired unit $i$, set
$R_{0,i}(\mathcal S):=\rho_{0,i}(\mathcal S)$. Squaring and specializing
Eq.~\ref{eq:app_error_geometry_bound} at $k=K$ yields the exact
normalized residual
\begin{equation}
E_{0,i}(\mathcal S)
=\frac{\|x_{0,i}^{\mathcal S}-x_{0,i}^{T}\|_2^2}
{\|x_{0,i}^{F}-x_{0,i}^{T}\|_2^2}
=\bigl(1-R_{0,i}(\mathcal S)\bigr)^2+\eta_{0,i}^2(\mathcal S).
\label{eq:app_exact_endpoint_residual}
\end{equation}
Let $\mathcal C$ contain the common paired units with finite squared denominator $D_i=\|x_{0,i}^{F}-x_{0,i}^{T}\|_2^2\ge10^{-12}$. The empirical objective is
\begin{equation}
\widehat J_{\mathcal C}(\mathcal S)
=\frac{1}{|\mathcal C|}\sum_{i\in\mathcal C}E_{0,i}(\mathcal S).
\label{eq:app_endpoint_objective}
\end{equation}

For an existing schedule $\mathcal S$ and an added higher-precision placement
$\mathcal A$, define
\begin{equation}
v_{0,i}^{\mathcal S}=x_{0,i}^{T}-x_{0,i}^{\mathcal S},\qquad
u_{0,i}^{\mathcal A\mid\mathcal S}
=x_{0,i}^{\mathcal S\cup\mathcal A}-x_{0,i}^{\mathcal S}.
\label{eq:app_conditional_vectors}
\end{equation}

\paragraph{Proof of Proposition~\ref{prop:exact-conditional-gain}.}
For any valid paired unit $i$, the claim is
\begin{equation}
\begin{aligned}
&E_{0,i}(\mathcal S)-E_{0,i}(\mathcal S\cup\mathcal A)\\
&=\frac{2\langle v_{0,i}^{\mathcal S},
u_{0,i}^{\mathcal A\mid\mathcal S}\rangle
-\|u_{0,i}^{\mathcal A\mid\mathcal S}\|_2^2}
{\|x_{0,i}^{F}-x_{0,i}^{T}\|_2^2}.
\end{aligned}
\label{eq:app_exact_conditional_gain}
\end{equation}
The candidate residual is
$x_{0,i}^{T}-x_{0,i}^{\mathcal S\cup\mathcal A}
=v_{0,i}^{\mathcal S}-u_{0,i}^{\mathcal A\mid\mathcal S}$.
Expanding
$\|v_{0,i}^{\mathcal S}\|_2^2-
\|v_{0,i}^{\mathcal S}-u_{0,i}^{\mathcal A\mid\mathcal S}\|_2^2$
and dividing by the common FP4--reference denominator gives
Eq.~\ref{eq:app_exact_conditional_gain}. \hfill$\square$

\paragraph{AVGBit and placement length.}
Let $M=|\mathcal L|$ and
$\mathcal A_0=\mathcal K\times\{0\}$ denote the fixed block-0 8-bit
assignment. For schedule $\mathcal S$, define the additional 8-bit-position set
\[
\mathcal A_+(\mathcal S)
=\left[\bigcup_{(W,g)\in\mathcal S}W\times g\right]\setminus\mathcal A_0.
\]
AVGBit assigns 8-bit labels to
$\mathcal A_0\cup\mathcal A_+(\mathcal S)$ and FP4 labels to the remaining
positions of the $K\times M$ allocation grid:
\begin{equation}
\bar B(\mathcal S)
=\frac{8|\mathcal A_0\cup\mathcal A_+(\mathcal S)|+
4(KM-|\mathcal A_0\cup\mathcal A_+(\mathcal S)|)}{KM}
=4+\frac4M+\frac{4|\mathcal A_+(\mathcal S)|}{KM}.
\label{eq:app_schedule_avgbit}
\end{equation}
Define
\begin{equation}
B_0=4+\frac4M,\qquad
\alpha=\frac{4(M-1)}{KM}.
\label{eq:app_avgbit_coordinates}
\end{equation}
For placements spanning all schedulable blocks, let
$L=|\bigcup_j W_j|$ be their de-duplicated total temporal length. Every fully
selected execution upgrades $M-1$ positions, so
$|\mathcal A_+(\mathcal S)|=L(M-1)$ and
\begin{equation}
\bar B(L)=B_0+\alpha L.
\label{eq:app_avgbit_to_length}
\end{equation}
For a feasible, nonempty allocation $\bar B$ that uses the available AVGBit
exactly, the placement length is
\begin{equation}
L(\bar B)=\frac{\bar B-B_0}{\alpha}.
\label{eq:app_budget_implied_length}
\end{equation}
Let $H=|\mathcal K_{\mathrm{mid}}|$. Under a hard cap, the feasible integer
length is
\[
L_{\mathrm{cap}}(\bar B)=\min\!\left\{H,
\left\lfloor\frac{\bar B-B_0}{\alpha}\right\rfloor
\right\}.
\]
For successive budgets, $L_1=L_{\mathrm{cap}}(\bar B_1)$ and $L_2=L_{\mathrm{cap}}(\bar B_2)-L_1$. If $L_2=0$, the only second-stage choice is stopping.

\paragraph{Finite placement family at a fixed allocation.}
Fix an integer first-stage length $L_1\in\{1,\ldots,32\}$ and define
\begin{equation}
\Omega_1(L_1)=\{[s,s+L_1):s=10,\ldots,42-L_1\}.
\label{eq:app_first_window_family}
\end{equation}
Let $g_{\mathrm{full}}=\mathcal L\setminus\{0\}$ be the schedulable block
set after the fixed 8-bit block-0 assignment. For $W\in\Omega_1(L_1)$, let
$\mathcal S_1(W)=\{(W,g_{\mathrm{full}})\}$.
Suppose every member is evaluated on the same valid matched construction set
$\mathcal P_1$.
Then
\begin{equation}
W_1^*
\in\operatorname*{arg\,min}_{W\in\Omega_1(L_1)}
\widehat J_{\mathcal P_1}(\mathcal S_1(W))
\label{eq:app_exact_finite_erm}
\end{equation}
minimizes the empirical objective over the $33-L_1$ placements.

Exact ties among nonempty candidates are resolved by lower mean $\eta_0$, then
lower worst-case $E_{0,i}$, and finally the smallest start index. In the
conditional family, if the stopping action remains tied with the resulting
nonempty winner on $\bar E_0$, mean $\eta_0$, and worst-case $E_{0,i}$, the
stopping action is preferred.

Let $\mathcal S_1=\{(W_1^*,g_{\mathrm{full}})\}$ be the fixed prefix selected
on $\mathcal P_1$. For $W_1^*=[a,b)$ and positive incremental length $L_2$,
the prompt-disjoint second construction set $\mathcal P_2$ evaluates
\[
\Omega_2(W_1^*,L_2)=\{\varnothing\}\cup
\{[s,s+L_2):\max\{b,10\}\le s\le42-L_2\}.
\]
For nonempty $W$, let $u_2(W)=(W,g_{\mathrm{full}})$ and
$\mathcal S_2(W)=\mathcal S_1\cup\{u_2(W)\}$; define
$\mathcal S_2(\varnothing)=\mathcal S_1$. The conditional gain is
\begin{equation}
\widehat G_2(W\mid\mathcal S_1)
=\widehat J_{\mathcal P_2}(\mathcal S_1)
-\widehat J_{\mathcal P_2}(\mathcal S_2(W)).
\label{eq:app_conditional_residual_improvement}
\end{equation}
Stopping has zero gain, while every nonempty action uses the same incremental
allocation. Complete enumeration therefore gives the fixed-prefix empirical
choice
\begin{equation}
W_2^*\in\arg\max_{W\in\Omega_2(W_1^*,L_2)}
\widehat G_2(W\mid\mathcal S_1).
\label{eq:app_exact_conditional_choice}
\end{equation}

\paragraph{Stopping and search cost.}
If $\varnothing\in\Omega_2$ and
$\widehat G_2(\varnothing\mid\mathcal S_1)=0$, the exact conditional choice
$W_2^*$ satisfies
\begin{equation}
\widehat J_{\mathcal P_2}(\mathcal S_2(W_2^*))
\le \widehat J_{\mathcal P_2}(\mathcal S_1),
\end{equation}
because stopping has zero gain. Scoring both families takes $O(|\mathcal P_1||\Omega_1|+|\mathcal P_2||\Omega_2|)$ full denoising runs, apart from shared anchors.

\paragraph{Recursive form.}
The same construction extends to additional increments. For a fixed prefix
$\mathcal S_{j-1}$, a finite family $\Omega_j(\mathcal S_{j-1})$ containing
$\varnothing$ defines
\begin{equation}
\widehat G_j(W\mid\mathcal S_{j-1})
=\widehat J_{\mathcal P_j}(\mathcal S_{j-1})
-\widehat J_{\mathcal P_j}(\mathcal S_j(W)).
\end{equation}
The next placement maximizes this gain over $\Omega_j$ and requires $O(|\mathcal P_j||\Omega_j|)$ full denoising runs.

\section{Schedule Construction and Evaluation}
\label{app:schedule-construction}

\subsection{First-stage placement evaluation}

At AVGBit $4.9067$, each candidate upgrades ten consecutive steps. We ranked all 23 starts ($s=10,\ldots,32$) by $\bar E_0$ on the same 16 calibration inputs. Table~\ref{tab:compact_window_construction} reports the selected, runner-up, and stopping values; Table~\ref{tab:app_exact_window_selection_stability} reports bootstrap stability.

A separate length-15 family selected $[10,25)$ with $\bar E_0=0.3616$. We omit its 18-row ranking and retain the family result in Table~\ref{tab:app_length_frontier_results}.

At each length we also evaluated three noncontiguous schedules. Their
execution indices are sampled without replacement from
$\{10,\ldots,41\}$, using fixed RNG seeds 2026071701--2026071703 for $L=10$
and 2026071711--2026071713 for $L=15$.
Table~\ref{tab:app_random_timestep_comparisons} records the exact index sets,
$\bar E_0$, and paired intervals.

\begin{table}[!htbp]
\centering
\scriptsize
\setlength{\tabcolsep}{3.2pt}
\caption{Prespecified random non-contiguous execution-index schedules at
matched AVGBit on the 16-unit construction set. The final column is the
selected contiguous placement minus each non-contiguous schedule, so negative values favor the
selected placement.}
\label{tab:app_random_timestep_comparisons}
\begin{adjustbox}{max width=\linewidth}\begin{tabular}{cclrc}
\toprule
Length & Schedule & 8-bit execution indices & $\bar E_0$ &
$\Delta\bar E_0$ [paired 95\% interval] \\
\midrule
10 & Selected & $[10,20)$ & \textbf{0.520232} & Ref. \\
10 & Non-contig. 1 &
$\{12,13,14,17,21,23,32,34,35,39\}$ & 0.601349 &
$-0.081117$ [$-0.109203,-0.053307$] \\
10 & Non-contig. 2 &
$\{12,13,17,19,31,32,34,36,37,41\}$ & 0.645202 &
$-0.124970$ [$-0.155593,-0.095273$] \\
10 & Non-contig. 3 &
$\{11,13,21,26,27,33,35,38,40,41\}$ & 0.654408 &
$-0.134175$ [$-0.169389,-0.098394$] \\
\midrule
15 & Selected & $[10,25)$ & \textbf{0.361579} & Ref. \\
15 & Non-contig. 1 &
$\{15,16,21,22,26,28,29,31,33,34,35,36,38,39,41\}$ & 0.537943 &
$-0.176364$ [$-0.218968,-0.135576$] \\
15 & Non-contig. 2 &
$\{11,12,15,16,17,18,20,22,23,30,33,36,38,39,40\}$ & 0.422092 &
$-0.060513$ [$-0.084827,-0.037374$] \\
15 & Non-contig. 3 &
$\{11,12,15,17,19,20,22,23,27,30,31,33,35,36,37\}$ & 0.439238 &
$-0.077659$ [$-0.103851,-0.052983$] \\
\bottomrule
\end{tabular}\end{adjustbox}
\end{table}

All six noncontiguous schedules had higher $\bar E_0$ than the selected contiguous placement of the same length.

\subsection{Conditional placement with a fixed first stage}

With $W_1=[10,20)$ fixed, the second calibration set evaluates 13 placements $[s,s+10)$ for $s=20,\ldots,32$, plus stopping at $W_1$. Table~\ref{tab:compact_window_construction} reports the selected, adjacent, and stopping values; Table~\ref{tab:app_exact_window_selection_stability} reports stability.

Adding $[22,32)$ reduces $\bar E_0$ by $58.6\%$ relative to stopping.

\begin{table}[!htbp]
\centering
\small
\setlength{\tabcolsep}{3.2pt}
\caption{Stability of the exact finite-family minimizers under 10,000
paired-prompt bootstrap resamples and 16 leave-one-out (LOO) rerankings.
The top-five region is fixed from the full-data ranking; parent gain is
FP4 anchor$\rightarrow W_1$ or first placement$\rightarrow W_2$.}
\label{tab:app_exact_window_selection_stability}
\begin{adjustbox}{max width=\linewidth}\begin{tabular}{lcccc}
\toprule
Problem & Bootstrap winner & LOO retention & Top-5 region & Parent gain $>0$ \\
\midrule
$W_1=[10,20)$ & 96.03\% & 16/16 & 100.00\% & 100.00\% \\
$W_2=[22,32)$ & 46.92\% & 13/16 & 87.69\% & 100.00\% \\
\bottomrule
\end{tabular}\end{adjustbox}
\end{table}

Table~\ref{tab:app_exact_window_selection_stability} reports the selection stability of the second placement.

The paired 95\% interval between the two best second-stage starts includes zero. Starts 21--25 contain every leave-one-out winner and $87.69\%$ of bootstrap winners.

\paragraph{Normalization sensitivity.}
The minimum squared anchor--reference distance is $4.09\times10^4$ on $\mathcal P_1$ and $7.29\times10^4$ on
$\mathcal P_2$. Replacing the per-unit mean by the pooled energy ratio
$\sum_i E_{0,i}D_i/\sum_iD_i$, where
$D_i=\|x_{0,i}^F-x_{0,i}^T\|_2^2$, retains $[10,20)$ and $[22,32)$ as the
complete-family minimizers.

\subsection{Length-frontier results}

\begin{table}[!htbp]
\centering
\small
\setlength{\tabcolsep}{3.8pt}
\caption{Wan2.1-1.3B length-frontier results on two matched 16-unit
prompt--seed panels. Comparisons are made within panels: the length-5,
length-15, and contiguous length-20 constructions share one panel, and the
conditional length-10 construction uses an independent construction panel. Intervals
are paired 95\% percentile-bootstrap intervals over prompts.}
\label{tab:app_length_frontier_results}
\begin{adjustbox}{max width=\linewidth}\begin{tabular}{@{}lllrrrr@{}}
\toprule
Panel & Action after $[10,20)$ & Selected placement & AVGBit & $\bar E_0$ & Avg5 & Avg6 \\
\midrule
Length frontier & Stop & $\varnothing$ & 4.9067 & 0.520232 & 0.838211 & 0.771426 \\
Length frontier & $L_2=5$ & $[21,26)$ & 5.2933 & 0.359235 & 0.842296 & 0.774830 \\
Length frontier & Contiguous $L=20$ & $[10,30)$ & 5.6800 & 0.222560 & 0.844407 & 0.776589 \\
Length frontier & $L_2=15$ & $[23,38)$ & 6.0667 & 0.104093 & 0.846457 & 0.778297 \\
\midrule
Independent $L_2=10$ & Stop & $\varnothing$ & 4.9067 & 0.513750 & 0.846254 & 0.726045 \\
Independent $L_2=10$ & $L_2=10$ & $[22,32)$ & 5.6800 & 0.212635 & 0.853992 & 0.742910 \\
\bottomrule
\end{tabular}\end{adjustbox}

\vspace{3pt}
\begin{minipage}{0.98\textwidth}
\footnotesize
\raggedright
\textit{Paired changes from stopping.} On the shared length-frontier panel, the
$L_2=5$, contiguous-$L=20$, and $L_2=15$ rows change $\bar E_0$ by
$-0.160997\;[-0.171665,-0.150660]$,
$-0.297673\;[-0.316551,-0.279883]$, and
$-0.416139\;[-0.444239,-0.388242]$, respectively. Their Avg5 changes are
$+0.004085\;[+0.002395,+0.005582]$,
$+0.006196\;[+0.003837,+0.008512]$, and
$+0.008246\;[+0.005559,+0.010874]$. On the independent length-10 panel, the
selected action changes $\bar E_0$ by $-0.301115\;[-0.314526,-0.288244]$ and Avg5
by $+0.007738\;[+0.004294,+0.011360]$. \end{minipage}
\end{table}

Table~\ref{tab:app_length_frontier_results} reports the length-frontier result. Each selected extension improves over stopping; the contiguous length-20 family selects $[10,30)$.

\subsection{One-transition baseline}

The one-transition baseline scores the same nonempty placements as TAPS. For each calibration input and eligible step it replays FP4, the 8-bit tier, and BF16 from the same latent and sampler history. The first search follows the FP4 anchor and the second follows $W_1=[10,20)$. Let
$P$ denote the fixed, evenly spaced projection to the same 8,192 next-latent
elements for all three replays. Define
\begin{equation}
\begin{aligned}
D^{(4)}_{i,k}
&=\|P(x^{\mathrm{next}}_{i,k,\mathrm{FP4}}
      -x^{\mathrm{next}}_{i,k,\mathrm{BF16}})\|_2^2,\\
D^{(8)}_{i,k}
&=\|P(x^{\mathrm{next}}_{i,k,\mathrm{8bit}}
      -x^{\mathrm{next}}_{i,k,\mathrm{BF16}})\|_2^2,\\
\ell_{i,k}
&=\frac{D^{(8)}_{i,k}-D^{(4)}_{i,k}}{D^{(4)}_{i,k}},\qquad
Q_{\mathcal P_j}(W)
=\frac{1}{|\mathcal P_j|}
  \sum_{i\in\mathcal P_j}\sum_{k\in W}\ell_{i,k}.
\end{aligned}
\label{eq:one-transition-score}
\end{equation}
More negative values indicate a larger one-transition error reduction. The
lowest $Q_{\mathcal P_j}$ wins; an exact tie is resolved by the smallest start
index. All candidates use the common unit set satisfying finite scores and
$D^{(4)}_{i,k}>10^{-30}$ for every unit--execution pair.

The one-transition baseline selects $[10,20)$ first and $[20,30)$ second. A replication on 16 new inputs, prompt-disjoint from both calibration sets and the decoded evaluation, again selects $[10,20)$.

\begin{table}[!htbp]
\centering
\small
\setlength{\tabcolsep}{3.6pt}
\caption{Top three construction-panel placements for the two one-transition
baseline evaluations. Gap is $Q-Q_{\min}$.}
\label{tab:app_one_transition_selection}
\begin{adjustbox}{max width=\linewidth}\begin{tabular}{@{}llrr@{}}
\toprule
Search & Placement & $Q_{\mathcal P_j}$ & Gap \\
\midrule
First & $[10,20)$ & $-9.238836$ & $0$ \\
First & $[11,21)$ & $-9.227018$ & $+0.011818$ \\
First & $[12,22)$ & $-9.211927$ & $+0.026909$ \\
\midrule
Conditional second & $[20,30)$ & $-9.340537$ & $0$ \\
Conditional second & $[21,31)$ & $-9.328322$ & $+0.012215$ \\
Conditional second & $[22,32)$ & $-9.319173$ & $+0.021364$ \\
\bottomrule
\end{tabular}\end{adjustbox}
\end{table}

Table~\ref{tab:app_one_transition_selection} reports the top three construction-panel
placements for the two one-transition baseline searches.

On the prompt-disjoint replication panel, $[10,20)$ has
$Q=-9.422686$; $[11,21)$ and $[12,22)$ follow with gaps $0.017572$ and
$0.029753$. Fifteen of 16 unit-wise winners start at 10. On the original
construction panels, 11 of 16 units in the first-stage evaluation select start 10
and 14 of 16 in the conditional search select start 20.

\subsection{Independent construction on HunyuanVideo-1.5}

\begin{table}[!htbp]
\centering
\footnotesize
\setlength{\tabcolsep}{3.0pt}
\caption{HunyuanVideo-1.5 placement selection on two prompt-disjoint constructions. The decoded evaluation uses the original selections.}
\label{tab:app_hunyuan_construction_summary}
\begin{adjustbox}{max width=\linewidth}\begin{tabular}{@{}lllllll@{}}
\toprule
Construction & Run & Candidates & Prefix & Selected ($\bar E_0$) & Runner-up ($\bar E_0$) & Anchor/stop ($\bar E_0$) \\
\midrule
Original & $W_1$ & 23 placements & -- & $[10,20)$ (0.430145) & -- & FP4 (1.000000) \\
Original & $W_2$ & 13 placements $+$ stop & $[10,20)$ & $[21,31)$ (0.197709) & -- & stop (0.430958) \\
\midrule
Replication & $W_1$ & 23 placements & -- & $[10,20)$ (0.436375) & $[11,21)$ (0.465678) & FP4 (1.000000) \\
Replication & $W_2$ & 13 placements $+$ stop & $[10,20)$ & $[23,33)$ (0.296169) & $[22,32)$ (0.296541) & stop (0.414575) \\
\bottomrule
\end{tabular}\end{adjustbox}
\end{table}

Table~\ref{tab:app_hunyuan_construction_summary} reports both Hunyuan searches.

Both Hunyuan searches select $[10,20)$ first. The second placement starts at 21 in the original search and at 23 in the replication. In the replication, $[23,33)$ reduces the stopping residual by $28.56\%$ and leads $[22,32)$ by $0.000372$. The decoded evaluation uses the original schedule.

\section{Trajectory Evidence}
\label{app:trajectory-evidence}

\subsection{Geometry of fixed schedules}

For unit $i$, alignment is the cosine between $r_{0,i}$ and $d_{0,i}$,
reported as
\[
\frac{\langle r_{0,i},d_{0,i}\rangle}
{\|r_{0,i}\|_2\|d_{0,i}\|_2}.
\]
Normalized orthogonal displacement is
$\eta_{0,i}=\|r_{\perp,0,i}\|_2/\|d_{0,i}\|_2$, and
$\bar R_0=N^{-1}\sum_iR_{0,i}$. Table~\ref{tab:fixed_schedule_support}
reports their matched means with decoded Avg5.

\begin{table}[!htbp]
\centering
\scriptsize
\setlength{\tabcolsep}{2.2pt}
\caption{Trajectory geometry for fixed Wan2.1-1.3B schedules on 128 matched
units. The early-depth path requests
blocks 0--3 and therefore adds blocks 1--3 beyond the fixed 8-bit block-0
assignment.}
\label{tab:fixed_schedule_support}
\begin{adjustbox}{max width=\linewidth}\begin{tabular}{lccccc}
\toprule
attention schedule & AVGBit & $\bar{R}_0$ & Mean align. $\uparrow$ &
Mean $\eta_0$ $\downarrow$ & Avg5 \\
\midrule
TAPS-Lite & 4.9067 & 0.3979 & 0.7465 & 0.3505 & 0.8202 \\
Early-depth $W_2$ & 4.9867 & 0.4164 & 0.7525 & 0.3600 & 0.8208 \\
One-transition baseline & 5.6800 & 0.6709 & 0.9081 & 0.3060 & 0.8281 \\
\bottomrule
\end{tabular}\end{adjustbox}
\end{table}

\subsection{Early-segment precision comparison}

Replacing BF16 attention with the 8-bit tier at steps $[0,10)$ displaced all eight terminal latents away from the BF16 reference. The projection of the displacement onto the anchor-to-reference direction was negative in every trace, with mean normalized projection $-0.3194$.

\subsection{State-replacement experiment}

On 16 Wan2.1-1.3B inputs, we replaced the FP4 latent with its paired BF16 latent immediately before step 20 or 30, reset the sampler history, and resumed with FP4 attention. Relative to uninterrupted FP4,
replacement at 20 reduces the mean unsquared terminal L2 ratio $\|x^{S}_0-x^T_0\|_2/\|x^{F}_0-x^T_0\|_2$ by $0.422$
($[0.324,0.534]$) and changes Avg5 by $+0.0079$
($[+0.0020,+0.0137]$). Replacement at 30 gives a residual reduction of
$0.638$ ($[0.576,0.711]$) and an Avg5 change of $+0.0140$
($[+0.0064,+0.0215]$).

Resetting the sampler history alone at the same steps gave mean Avg5 changes of $+0.0045$ and $+0.0029$, with intervals that included zero.

\section{Complete Decoded Results}
\label{app:decoded-results}

\subsection{Main Wan2.1-1.3B evaluation}

\begin{table}[!htbp]
\centering
\scriptsize
\setlength{\tabcolsep}{2.2pt}
\caption{Terminal error, trajectory geometry, and VBench scores on 128 paired Wan2.1-1.3B inputs.}
\label{tab:app_wan1p3b_final_n128_core}
\begin{adjustbox}{max width=\linewidth}\begin{tabular}{@{}llcccccc@{}}
\toprule
attention schedule & Placement & AVGBit & $\bar E_0$ & $\bar R_0$ &
$\bar\eta_0$ & Avg5 & Avg6 \\
\midrule
FP4 anchor & -- & 4.1333 & 1.000000 & 0.000000 & 0.000000 & 0.808869 & 0.717026 \\
TAPS-Lite & $[10,20)$ & 4.9067 & 0.489564 & 0.397875 & 0.350487 & 0.820157 & 0.740756 \\
One-transition baseline & $[10,30)$ & 5.6800 & 0.204835 & \textbf{0.670924} & 0.306019 & 0.828088 & 0.753875 \\
\textbf{TAPS-Plus} & $[10,20)+[22,32)$ & 5.6800 & \textbf{0.202331} &
0.661143 & \textbf{0.291244} & \textbf{0.828124} & \textbf{0.755208} \\
8-bit reference & -- & 8.0000 & -- & -- & -- & 0.8338 & 0.7639 \\
BF16 attention & -- & Ref. & 0.000000 & 1.000000 & 0.000000 & 0.833880 & 0.763911 \\
\bottomrule
\end{tabular}\end{adjustbox}

\medskip
\begin{adjustbox}{max width=\linewidth}\begin{tabular}{@{}lcccccc@{}}
\toprule
attention schedule & Subject & Background & Motion & Dynamic & Aesthetic & Imaging \\
\midrule
FP4 anchor & 0.9592 & 0.9511 & 0.9887 & 0.2578 & 0.5353 & 0.6101 \\
TAPS-Lite & 0.9610 & 0.9527 & 0.9884 & 0.3438 & 0.5553 & 0.6434 \\
One-transition baseline & 0.9634 & \textbf{0.9551} & \textbf{0.9882} & 0.3828 & 0.5671 & 0.6667 \\
\textbf{TAPS-Plus} & \textbf{0.9635} & 0.9542 & \textbf{0.9882} & \textbf{0.3906} & \textbf{0.5678} & \textbf{0.6670} \\
8-bit reference & 0.9650 & 0.9567 & 0.9874 & 0.4141 & 0.5745 & 0.6855 \\
BF16 attention & 0.9650 & 0.9565 & 0.9874 & 0.4141 & 0.5749 & 0.6856 \\
\bottomrule
\end{tabular}\end{adjustbox}
\end{table}

Table~\ref{tab:app_wan1p3b_final_n128_core} reports terminal error and all VBench dimensions.
TAPS-Plus recovers $76.98\%$ ($[73.23\%,80.92\%]$) of the BF16--FP4 gap in Avg5. Its Avg6 recovery is $81.44\%$ ($[71.81\%,89.53\%]$). Compared with the one-transition baseline, it has lower mean orthogonal displacement ($0.291244$ versus $0.306019$) and lower mean parallel recovery ($0.661143$ versus $0.670924$). The endpoint identity accounts for the net result: the drop in $\eta_0^2$ outweighs the change in $(1-R_0)^2$. Table~\ref{tab:app_wan1p3b_final_n128_paired} gives the paired differences in terminal error and decoded scores.

\begin{table}[!htbp]
\centering
\scriptsize
\setlength{\tabcolsep}{3.0pt}
\caption{Paired TAPS-Plus effects on the main Wan2.1-1.3B evaluation.
Each delta is TAPS-Plus minus the named reference; positive Avg5 or Avg6 and
negative $\bar E_0$ favor TAPS-Plus.}
\label{tab:app_wan1p3b_final_n128_paired}
\begin{adjustbox}{max width=\linewidth}\begin{tabular}{llrr}
\toprule
Reference & Metric & Delta & Paired-bootstrap 95\% interval \\
\midrule
FP4 anchor & Avg5 & $+0.019255$ & [$+0.016795,+0.021791$] \\
FP4 anchor & Avg6 & $+0.038181$ & [$+0.027912,+0.049318$] \\
\midrule
One-transition baseline & Avg5 & $+0.000036$ & [$-0.000408,+0.000507$] \\
One-transition baseline & Avg6 & $+0.001332$ & [$-0.000254,+0.004185$] \\
One-transition baseline & $\bar E_0$ & $-0.002505$ & [$-0.004894,-0.000199$] \\
\midrule
TAPS-Lite & Avg5 & $+0.007967$ & [$+0.006813,+0.009197$] \\
TAPS-Lite & Avg6 & $+0.014451$ & [$+0.007699,+0.022130$] \\
TAPS-Lite & $\bar E_0$ & $-0.287233$ & [$-0.292757,-0.281904$] \\
\bottomrule
\end{tabular}\end{adjustbox}
\end{table}

\subsection{Additional prompt-disjoint Wan2.1-1.3B evaluation}

\begin{table}[!htbp]
\centering
\scriptsize
\setlength{\tabcolsep}{2.6pt}
\caption{Additional prompt-disjoint Wan2.1-1.3B evaluation of 32 matched
units. Selected placements, nearest placements at the same AVGBit, and the separate
length-15 placement are fixed before decoding.}
\label{tab:scheme_b_heldout_results}
\begin{adjustbox}{max width=\linewidth}\begin{tabular}{llcccc}
\toprule
attention schedule & Placement & AVGBit & $\bar E_0$ & Avg5 & Avg6 \\
\midrule
FP4 anchor & none & 4.1333 & 1.0000 & 0.8205 & 0.7098 \\
TAPS-Lite & $[10,20)$ & 4.9067 & \textbf{0.4673} & 0.8354 & 0.7535 \\
TAPS-Lite neighbor & $[11,21)$ & 4.9067 & 0.4852 & \textbf{0.8363} & \textbf{0.7542} \\
Length-15 placement & $[10,25)$ & 5.2933 & 0.3050 & 0.8422 & 0.7644 \\
\textbf{TAPS-Plus} & $[10,20)+[22,32)$ & 5.6800 & 0.1828 & \textbf{0.8476} & \textbf{0.7792} \\
TAPS-Plus neighbor & $[10,20)+[23,33)$ & 5.6800 & \textbf{0.1803} & 0.8473 & 0.7790 \\
BF16 attention & reference & Ref. & 0.0000 & 0.8546 & 0.7903 \\
\bottomrule
\end{tabular}\end{adjustbox}
\end{table}

\begin{table}[!htbp]
\centering
\scriptsize
\setlength{\tabcolsep}{3.0pt}
\caption{Paired contrasts on the additional prompt-disjoint Wan2.1-1.3B
evaluation of 32 matched units. The two schedule increments and placement
$\bar E_0$ comparisons use simultaneous centered intervals; the length-15 and
other secondary contrasts use pointwise paired-prompt intervals.}
\label{tab:app_paired_bootstrap_ci_full}
\begin{adjustbox}{max width=\linewidth}\begin{tabular}{@{}lccc@{}}
\toprule
Contrast & $\Delta\bar E_0$ & 95\% interval & $\Delta$Avg5 [95\% interval] \\
\midrule
TAPS-Lite $-$ FP4 anchor & $-0.532689$ & [$-0.547364,-0.518014$] &
$+0.014917$ [$+0.011322,+0.018512$] \\
TAPS-Plus $-$ TAPS-Lite & $-0.284536$ & [$-0.299212,-0.269861$] &
$+0.012158$ [$+0.008563,+0.015754$] \\
Length 15 $-$ TAPS-Lite & $-0.162270$ & [$-0.169250,-0.155754$] &
$+0.006848$ [$+0.004973,+0.008875$] \\
TAPS-Plus $-$ length 15 & $-0.122266$ & [$-0.127812,-0.117085$] &
$+0.005310$ [$+0.004036,+0.006690$] \\
TAPS-Lite $-$ $[11,21)$ & $-0.017933$ & [$-0.032609,-0.003258$] &
$-0.000891$ [$-0.001957,+0.000175$] \\
TAPS-Plus $-$ $W_2$ neighbor & $+0.002437$ & [$-0.012239,+0.017112$] &
$+0.000243$ [$-0.000318,+0.000804$] \\
\bottomrule
\end{tabular}\end{adjustbox}
\end{table}

Tables~\ref{tab:scheme_b_heldout_results} and \ref{tab:app_paired_bootstrap_ci_full}
report the prompt-disjoint evaluation.

Across the anchor, Lite, length-15, and Plus schedules, $\bar E_0$ decreases from $1.0000$ to $0.1828$ and Avg5 increases from $0.8205$ to $0.8476$.

\subsection{Additional noise seeds}

The same 16 prompts (IDs 64--79) are evaluated at noise seeds 11 and 99.

\begin{table}[!htbp]
\centering
\scriptsize
\setlength{\tabcolsep}{3.4pt}
\caption{Combined paired effects over the two additional seeds. Intervals use
hierarchical prompt--seed resampling.}
\label{tab:app_multi_seed_paired_results}
\begin{adjustbox}{max width=\linewidth}\begin{tabular}{lcc}
\toprule
Transition & $\Delta\bar E_0$ [95\% interval] & $\Delta$Avg5 [95\% interval] \\
\midrule
TAPS-Lite $-$ FP4 anchor & $-0.508361$ [$-0.528396,-0.488694$] &
$+0.011982$ [$+0.006161,+0.018522$] \\
TAPS-Plus $-$ TAPS-Lite & $-0.287804$ [$-0.301521,-0.274448$] &
$+0.006132$ [$+0.003151,+0.009282$] \\
TAPS-Plus $-$ $W_2$ neighbor & $-0.002547$ [$-0.006305,+0.000238$] &
$-0.000201$ [$-0.001051,+0.000445$] \\
\bottomrule
\end{tabular}\end{adjustbox}
\end{table}

Table~\ref{tab:app_multi_seed_paired_results} reports the two additional noise seeds.

Both schedule increments retain their $\bar E_0$ and Avg5 gains across the two
initial-noise seeds. The paired intervals between the selected and adjacent
second-stage placements include zero, matching the prompt-disjoint decoded
evaluation.

\subsection{Fixed-schedule comparisons}

The early-depth comparison adds the 8-bit tier on blocks 1--3 at $[20,30)$ after the full first placement. The contiguous placement upgrades all schedulable blocks over $[10,30)$.

\begin{table}[!htbp]
\centering
\scriptsize
\setlength{\tabcolsep}{3.0pt}
\caption{All six VBench dimensions for fixed attention schedules. The two
model blocks are independent matched evaluations of 128 prompt--seed units.
The early-depth path requests blocks 0--3 and therefore adds blocks 1--3 after
the fixed 8-bit block-0 assignment.}
\label{tab:app_full_vbench_results}
\begin{adjustbox}{max width=\linewidth}\begin{tabular}{lcccccccc}
\toprule
attention schedule & Subject & Background & Motion & Dynamic & Aesthetic & Imaging & Avg5 & Avg6 \\
\midrule
\multicolumn{9}{l}{\textit{Wan2.1-1.3B}} \\
FP4 anchor & 0.9592 & 0.9511 & 0.9887 & 0.2578 & 0.5353 & 0.6101 & 0.8089 & 0.7170 \\
TAPS-Lite & 0.9610 & 0.9527 & 0.9884 & 0.3438 & 0.5553 & 0.6434 & 0.8202 & 0.7408 \\
Early-depth $W_2$ (B1--3 added) &
0.9612 & 0.9517 & 0.9884 & 0.3359 & 0.5574 & 0.6454 & 0.8208 & 0.7400 \\
One-transition baseline & 0.9634 & 0.9551 & 0.9882 & 0.3828 & 0.5671 & 0.6667 & 0.8281 & 0.7539 \\
8-bit reference & 0.9650 & 0.9567 & 0.9874 & 0.4141 & 0.5745 & 0.6855 & 0.8338 & 0.7639 \\
BF16 attention & 0.9650 & 0.9565 & 0.9874 & 0.4141 & 0.5749 & 0.6856 & 0.8339 & 0.7639 \\
\midrule
\multicolumn{9}{l}{\textit{Wan2.1-14B}} \\
FP4 anchor & 0.9700 & 0.9586 & 0.9908 & 0.2578 & 0.5539 & 0.6232 & 0.8193 & 0.7257 \\
TAPS-Lite & 0.9719 & 0.9626 & 0.9910 & 0.2578 & 0.5717 & 0.6525 & 0.8299 & 0.7346 \\
Early-depth $W_2$ (B1--3 added) &
0.9725 & 0.9630 & 0.9907 & 0.2500 & 0.5752 & 0.6625 & 0.8328 & 0.7356 \\
Single contiguous placement & 0.9735 & 0.9649 & 0.9912 & 0.3047 & 0.5836 & 0.6710 & 0.8368 & 0.7482 \\
8-bit reference & 0.9739 & 0.9673 & 0.9914 & 0.3203 & 0.5912 & 0.6835 & 0.8415 & 0.7546 \\
BF16 attention & 0.9743 & 0.9679 & 0.9914 & 0.3203 & 0.5912 & 0.6833 & 0.8416 & 0.7547 \\
\bottomrule
\end{tabular}\end{adjustbox}
\end{table}

\begin{table}[!htbp]
\centering
\small
\setlength{\tabcolsep}{4.0pt}
\caption{Paired Avg5 changes for fixed-layout alternatives. Each Wan scale
uses its own 128-unit matched evaluation.}
\label{tab:app_fixed_schedule_paired_ci}
\begin{adjustbox}{max width=\linewidth}\begin{tabular}{lcc}
\toprule
Within-model comparison & $\Delta$Avg5 & Paired-bootstrap 95\% interval \\
\midrule
1.3B one-transition baseline $-$ TAPS-Lite & $+0.0079$ & [$+0.0068,+0.0092$] \\
14B single contiguous $-$ TAPS-Lite & $+0.0069$ & [$+0.0056,+0.0083$] \\
14B early-depth $W_2$ $-$ TAPS-Lite & $+0.0029$ & [$+0.0009,+0.0051$] \\
\bottomrule
\end{tabular}\end{adjustbox}
\par\smallskip
\begin{minipage}{\columnwidth}
\raggedright
\footnotesize
The 1.3B early-depth comparison is reported as a mean in Table~\ref{tab:app_full_vbench_results}.
\end{minipage}
\end{table}

Tables~\ref{tab:app_full_vbench_results} and \ref{tab:app_fixed_schedule_paired_ci}
report the fixed-schedule comparisons.

\subsection{Cross-scale schedule reuse on Wan2.1-14B}

\begin{table}[!htbp]
\centering
\scriptsize
\setlength{\tabcolsep}{3.0pt}
\caption{Wan2.1-14B decoded and trajectory results on 128 matched units. The
two-stage schedule reuses the $[10,20)+[22,32)$ placement; the
single contiguous placement uses the same allocation.}
\label{tab:app_14b_128_vbench_breakdown}
\begin{adjustbox}{max width=\linewidth}\begin{tabular}{lccccc}
\toprule
attention schedule & AVGBit & $\bar E_0$ & $\bar R_0$ & Avg5 & Avg6 \\
\midrule
FP4 anchor & 4.1000 & 1.0000 & 0.0000 & 0.8193 & 0.7257 \\
TAPS-Lite & 4.8800 & 0.4081 & 0.5091 & 0.8299 & 0.7346 \\
Early-depth $W_2$ (B1--3 added) & 4.9400 & -- & 0.4029 & 0.8328 & 0.7356 \\
Single contiguous placement & 5.6600 & 0.1726 & \textbf{0.7402} & 0.8368 & \textbf{0.7482} \\
\textbf{TAPS-Plus (reused)} & 5.6600 & \textbf{0.1721} & 0.7323 & \textbf{0.8370} & 0.7470 \\
8-bit reference & 8.0000 & -- & -- & 0.8415 & 0.7546 \\
BF16 attention & Ref. & 0.0000 & -- & 0.8416 & 0.7547 \\
\bottomrule
\end{tabular}\end{adjustbox}
\par\smallskip
\begin{minipage}{\textwidth}
\raggedright
\footnotesize
Dashes indicate unreported trajectory statistics.
\end{minipage}
\end{table}

Table~\ref{tab:app_14b_128_vbench_breakdown} reports the full 14B breakdown.

Relative to the first-stage schedule, the transferred second placement changes
$\bar E_0$ by $-0.236029$ with interval
$[-0.252871,-0.218144]$, a $57.84\%$ conditional reduction, and increases
Avg5 by $+0.007060$. It recovers 79.4\% of the 14B Avg5 gap between the FP4 anchor and BF16 attention. The paired
$\bar E_0$ difference from the single contiguous placement at the same AVGBit is $-0.000537$
with interval $[-0.001899,+0.000816]$.

\subsection{HunyuanVideo-1.5 decoded evaluation}

The 32 evaluation inputs use the $[10,20)+[21,31)$ schedule selected in the original Hunyuan search (Appendix~\ref{app:schedule-construction}).

\begin{table}[!htbp]
\centering
\scriptsize
\setlength{\tabcolsep}{1.4pt}
\caption{Terminal error and VBench results on 32 HunyuanVideo-1.5 inputs.}
\label{tab:app_hunyuan_vbench_full}
\begin{adjustbox}{max width=\linewidth}\begin{tabular}{@{}llcccccccccc@{}}
\toprule
attention schedule & Placement & AVGBit & $\bar E_0$ & Subject & Backg. & Motion & Dynamic &
Aesthetic & Imaging & Avg5 & Avg6 \\
\midrule
FP4 anchor & -- & 4.0741 & 1.0000 & 0.8571 & 0.9118 & 0.9915 & 0.9688 &
0.5071 & 0.5861 & 0.7707 & 0.8037 \\
TAPS-Lite & $[10,20)$ & 4.8593 & 0.4173 & 0.8734 & 0.9104 & 0.9911 & 0.9688 &
0.5135 & 0.6020 & 0.7781 & 0.8098 \\
\textbf{TAPS-Plus} & $[10,20)+[21,31)$ & 5.6444 & 0.2327 &
0.8897 & 0.9091 & 0.9909 & 0.9688 & 0.5147 & 0.6116 & 0.7832 & 0.8141 \\
8-bit reference & -- & 8.0000 & 0.1505 & 0.9048 & 0.9217 & 0.9902 &
0.9688 & 0.5220 & 0.6186 & 0.7914 & 0.8210 \\
BF16 attention & -- & Ref. & 0.0000 & 0.9055 & 0.9181 & 0.9904 & 0.9688 &
0.5215 & 0.6206 & 0.7912 & 0.8208 \\
\bottomrule
\end{tabular}\end{adjustbox}
\end{table}

Table~\ref{tab:app_hunyuan_vbench_full} reports the full Hunyuan evaluation.

The selected schedule recovers $60.9\%$ of the BF16--FP4 Avg5 gap. The first placement contributes $+0.007348$ Avg5 ($[+0.003366,+0.011322]$) and the second adds $+0.005122$ ($[+0.003225,+0.006990]$).

\begin{table}[!htbp]
\centering
\scriptsize
\setlength{\tabcolsep}{3.0pt}
\caption{Placement and depth comparisons on the 32 HunyuanVideo-1.5 evaluation inputs. The early-depth extension upgrades blocks 1--3. Deltas are candidate minus reference.}
\label{tab:app_hunyuan_decoded_comparisons}
\begin{adjustbox}{max width=\linewidth}\begin{tabular}{@{}llrrr@{}}
\toprule
attention schedule & Placement & AVGBit & Avg5 & Avg6 \\
\midrule
TAPS-Lite & $[10,20)$ & 4.8593 & 0.778067 & 0.809848 \\
TAPS-Lite neighbor & $[11,21)$ & 4.8593 & \textbf{0.778452} & \textbf{0.810168} \\
Early-depth extension & $[10,20)+[20,30)$ & 4.9037 &
0.781478 & 0.812690 \\
\textbf{Selected TAPS-Plus} & $[10,20)+[21,31)$ & 5.6444 & 0.783190 & 0.814117 \\
Single contiguous placement & $[10,30)$ & 5.6444 & \textbf{0.783651} & \textbf{0.814501} \\
\bottomrule
\end{tabular}\end{adjustbox}

\medskip
\begin{adjustbox}{max width=\linewidth}\begin{tabular}{@{}lrrrrrr@{}}
\toprule
attention schedule & Subject & Background & Motion & Dynamic & Aesthetic & Imaging \\
\midrule
TAPS-Lite & \textbf{0.873388} & 0.910406 & 0.991071 & \textbf{0.968750} & \textbf{0.513453} & 0.602019 \\
TAPS-Lite neighbor & 0.871930 & \textbf{0.915005} & \textbf{0.991173} & \textbf{0.968750} & 0.511356 & \textbf{0.602796} \\
Early-depth extension & 0.886764 & 0.913256 & 0.991111 & 0.968750 & 0.511215 & 0.605046 \\
\textbf{Selected TAPS-Plus} & 0.889665 & \textbf{0.909081} & 0.990908 & \textbf{0.968750} & 0.514745 & \textbf{0.611550} \\
Single contiguous placement & \textbf{0.891066} & 0.908813 & \textbf{0.990927} & \textbf{0.968750} & \textbf{0.518412} & 0.609038 \\
\bottomrule
\end{tabular}\end{adjustbox}

\medskip
\begin{adjustbox}{max width=\linewidth}\begin{tabular}{@{}llrr@{}}
\toprule
Candidate minus reference & Metric & Delta & Paired-bootstrap 95\% interval \\
\midrule
Selected TAPS-Plus $-$ FP4 anchor & Avg5 & $+0.012470$ & [$+0.008083,+0.017008$] \\
Selected TAPS-Plus $-$ FP4 anchor & Avg6 & $+0.010392$ & [$+0.006741,+0.014247$] \\
Selected TAPS-Plus $-$ FP4 anchor & $\bar E_0$ & $-0.767289$ & [$-0.785131,-0.749623$] \\
\midrule
Single contiguous $-$ TAPS-Plus & Avg5 & $+0.000461$ & [$-0.000806,+0.001780$] \\
Single contiguous $-$ TAPS-Plus & Avg6 & $+0.000385$ & [$-0.000672,+0.001483$] \\
Neighboring first $-$ TAPS-Lite & Avg5 & $+0.000384$ & [$-0.002011,+0.002821$] \\
Neighboring first $-$ TAPS-Lite & Avg6 & $+0.000320$ & [$-0.001676,+0.002351$] \\
Early-depth $-$ TAPS-Lite & Avg5 & $+0.003411$ & [$+0.001139,+0.005589$] \\
Early-depth $-$ TAPS-Lite & Avg6 & $+0.002843$ & [$+0.000949,+0.004658$] \\
Early-depth $-$ TAPS-Plus & Avg5 & $-0.001711$ & [$-0.003683,+0.000228$] \\
Early-depth $-$ TAPS-Plus & Avg6 & $-0.001426$ & [$-0.003069,+0.000190$] \\
\bottomrule
\end{tabular}\end{adjustbox}
\end{table}

Table~\ref{tab:app_hunyuan_decoded_comparisons} reports the Hunyuan placement and early-depth comparisons.

\begin{figure}[!htbp]
\centering
\includegraphics[width=0.92\textwidth,alt={Avg5 gain over the FP4 anchor versus AVGBit across the three evaluated model panels.}]{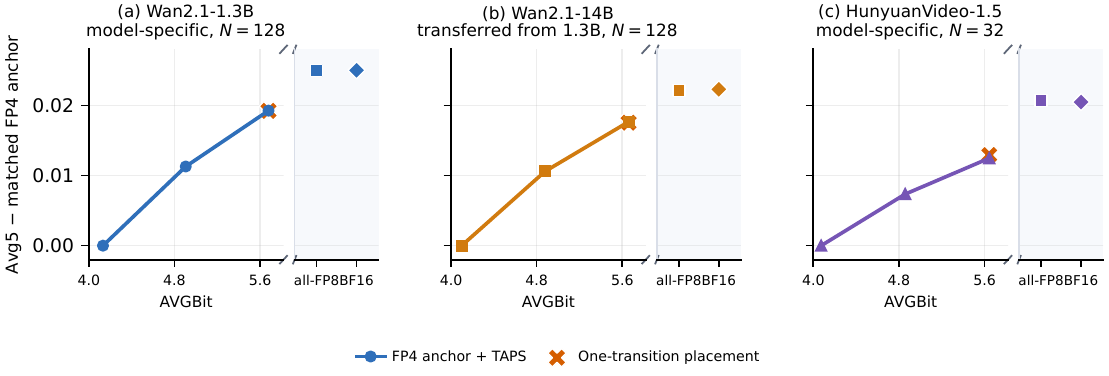}
\input{Figures/fig_avgbit_tradeoff_caption}
\label{fig:avgbit_tradeoff}
\end{figure}

Figure~\ref{fig:avgbit_tradeoff} summarizes the AVGBit--quality tradeoff across the evaluated schedules. At the highest evaluated AVGBit, Avg5 is within 0.0057, 0.0045, and 0.0082 of the 8-bit reference on Wan2.1-1.3B, Wan2.1-14B, and HunyuanVideo-1.5, respectively.

\subsection{Qualitative examples on Wan2.1-1.3B}

\paragraph{Matched detail cases.}
In Figure~\ref{fig:main-local-detail-recovery}, the first row has the
TAPS-Plus--FP4 Avg5 gain closest to the panel median. After excluding that unit,
the second has the smallest absolute Avg5 difference between TAPS-Plus and the
one-transition baseline. Both are selected from the final 128-unit table.
Every column uses frame 40 and the same centered $416\times416$
crop from the native $832\times480$ frame.

\begin{figure}[!htbp]
\centering
\includegraphics[width=0.92\textwidth,alt={Frame 40 comparisons for three validation prompts across FP4 anchor, Lite, Plus, a neighbor, and BF16 attention.}]{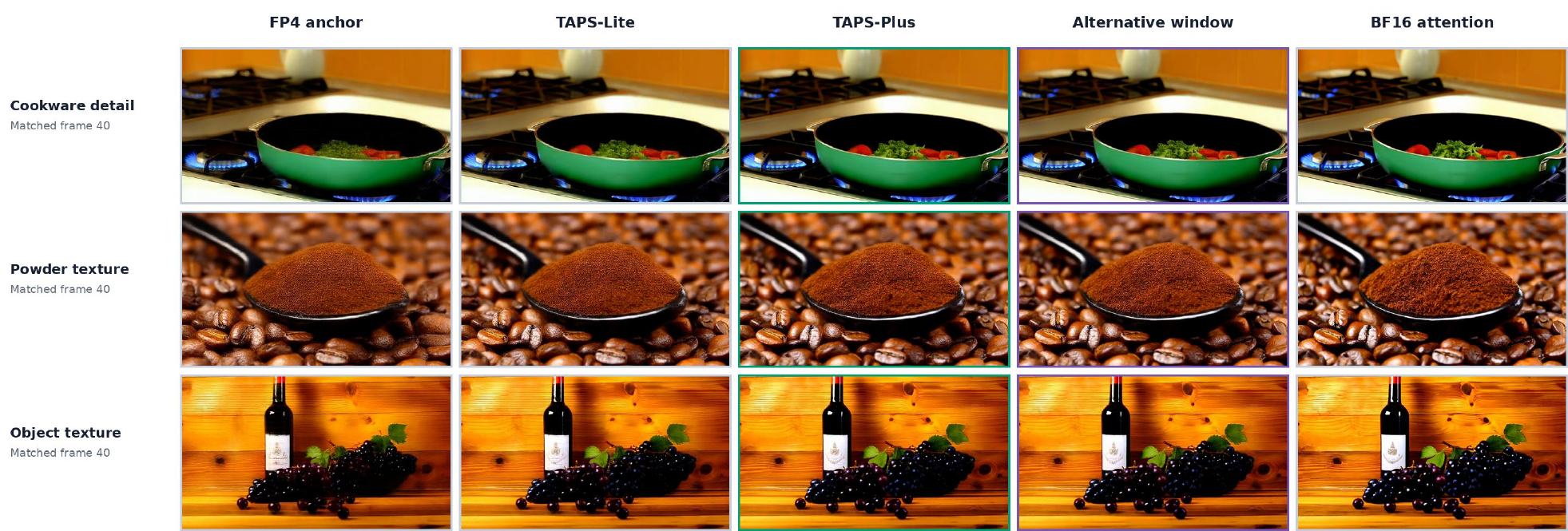}
\caption{Frame 40 of matched 81-frame trajectories from the 32-input validation panel. Columns show the FP4 anchor, Lite, Plus, the $[23,33)$ neighbor, and BF16 attention.}
\label{fig:app_residual_crop_inspections}
\end{figure}

\paragraph{Full frames from the 32-input evaluation.}
Figure~\ref{fig:app_residual_crop_inspections} uses completed trajectories from the
additional prompt-disjoint evaluation. We selected three inputs by paired Avg5:
prompt 291 is the lower median of the TAPS-Plus--TAPS-Lite gain,
prompt 288 minimizes the absolute selected--neighbor difference, and prompt
293 has the smallest TAPS-Plus--TAPS-Lite gain.

\section{Composition with Low-Bit Linear Quantization}
\label{app:linear-plugin}

We reused $[10,20)+[22,32)$ at both Wan scales with per-channel FP8 or block-wise NVFP4 Linear layers. Each model--backend pair uses 32 matched inputs.

\par
\begingroup
\centering
\small
\setlength{\tabcolsep}{1.5pt}
\captionof{table}{Avg5 difference between TAPS-Plus and BF16 attention with the same quantized Linear layers ($N=32$ per pair).}
\label{tab:linear_plugin_results}
\begin{adjustbox}{max width=\linewidth}\begin{tabular}{@{}llcc@{}}
\toprule
Model & Linear & $\Delta$Avg5 (Plus minus BF16) & Paired 95\% interval \\
\midrule
Wan2.1-1.3B & FP8 & $-0.006938$ & $[-0.009959,-0.003977]$ \\
Wan2.1-1.3B & NVFP4 & $-0.007318$ & $[-0.009624,-0.005045]$ \\
Wan2.1-14B & FP8 & $-0.004071$ & $[-0.005926,-0.002394]$ \\
Wan2.1-14B & NVFP4 & $-0.005503$ & $[-0.007863,-0.003263]$ \\
\bottomrule
\end{tabular}\end{adjustbox}
\par
\endgroup

\par
\begingroup
\centering
\scriptsize
\setlength{\tabcolsep}{2.8pt}
\captionof{table}{Full VBench results with low-bit Linear backends at both Wan2.1
scales. Each model--backend setting contains 32 matched units and pairs BF16
attention with the fixed two-stage placement $[10,20)+[22,32)$.}
\label{tab:app_linear_plugin_results_full}
\begin{adjustbox}{max width=\linewidth}\begin{tabular}{lllccccccccc}
\toprule
Model & Linear & attention & AVGBit & Subject & Background &
Motion & Dynamic & Aesthetic & Imaging & Avg5 & Avg6 \\
\midrule
1.3B & FP8 & BF16 attention & Ref. & 0.9633 & 0.9591 &
0.9882 & 0.4063 & 0.5682 & 0.6957 & 0.8349 & 0.7634 \\
1.3B & FP8 & TAPS-Plus & 5.6800 & 0.9613 & 0.9542 &
0.9886 & 0.3750 & 0.5652 & 0.6705 & 0.8280 & 0.7525 \\
\midrule
1.3B & NVFP4 & BF16 attention & Ref. & 0.9607 & 0.9507 &
0.9872 & 0.4063 & 0.5608 & 0.6913 & 0.8301 & 0.7595 \\
1.3B & NVFP4 & TAPS-Plus & 5.6800 & 0.9563 & 0.9512 &
0.9878 & 0.2813 & 0.5532 & 0.6656 & 0.8228 & 0.7326 \\
\midrule
14B & FP8 & BF16 attention & Ref. & 0.9774 & 0.9681 &
0.9910 & 0.3438 & 0.5913 & 0.7036 & 0.8463 & 0.7625 \\
14B & FP8 & TAPS-Plus & 5.6600 & 0.9769 & 0.9668 &
0.9910 & 0.2813 & 0.5847 & 0.6917 & 0.8422 & 0.7487 \\
\midrule
14B & NVFP4 & BF16 attention & Ref. & 0.9799 & 0.9670 &
0.9910 & 0.3438 & 0.6001 & 0.6863 & 0.8449 & 0.7614 \\
14B & NVFP4 & TAPS-Plus & 5.6600 & 0.9789 & 0.9645 &
0.9908 & 0.3125 & 0.5927 & 0.6699 & 0.8394 & 0.7516 \\
\bottomrule
\end{tabular}\end{adjustbox}
\par
\endgroup

Table~\ref{tab:linear_plugin_results} reports the matched Avg5 difference, and
Table~\ref{tab:app_linear_plugin_results_full} gives all six VBench dimensions.

\section{Backend Consistency and Kernel Validation}
\label{app:backend-validation}

The schedule construction and decoded evaluations use the Triton FP4 implementation. The B200 request-level check (Table~\ref{tab:request}) and the experiments in Appendix~\ref{app:followup} use native CuTe FP4.

All reported FP4 calls execute on hardware. The quality panel uses the
repository-local Triton NVFP4 path; the request-level panel uses a native CuTe SM100
path. Both follow the SageAttention3 microscaling numerical design through
repository-local implementations.

\paragraph{Numerical semantics.}
Let Q, K, V, and P denote queries, keys, values, and streamed softmax
probabilities, respectively; PV is the probability--value product. Following
the SageAttention3 microscaling numerical design~\cite{zhang2025sageattention3},
the FP4 tier centers Q and K, represents Q/K/V and P in NVFP4 E2M1, and uses FP8 E4M3
local scales over groups of 16 values, together with tensor-level global
scales.
QK score and PV output products accumulate in FP32 in the FP4
implementation, and the output is cast back to the model input dtype. The 8-bit tier calls \texttt{sageattn\_qk\_int8\_pv\_fp8\_cuda} from the SageAttention implementation~\cite{sageattentioncode}. In our configuration, $Q$ and $K$ use per-warp INT8 quantization, and the FP8 $PV$ product uses FP16 accumulation with an FP32 buffer.

\subsection{Implementation checks}

\par
\begingroup
\centering
\scriptsize
\setlength{\tabcolsep}{3.6pt}
\captionof{table}{Same-input consistency checks for the FP4 implementation
at representative Wan2.1 attention shapes.}
\label{tab:app_fp4_kernel_operator_validation}
\begin{adjustbox}{max width=\linewidth}\begin{tabular}{llcccc}
\toprule
Check & Shape & Max $|\Delta\mathrm{out}|$ & Mean $|\Delta\mathrm{out}|$ &
Max $|\Delta\mathrm{LSE}|$ & Pass \\
\midrule
K-layout equivalence & $1{\times}12{\times}4096{\times}128$ & 0.0 & 0.0 & 0.0 & yes \\
K-layout equivalence & $1{\times}12{\times}8192{\times}128$ & 0.0 & 0.0 & 0.0 & yes \\
K-layout equivalence & $1{\times}12{\times}16384{\times}128$ & 0.0 & 0.0 & 0.0 & yes \\
Long-sequence equivalence & $1{\times}12{\times}32760{\times}128$ & 0.0 & 0.0 & 0.0 & yes \\
\bottomrule
\end{tabular}\end{adjustbox}
\vspace{2pt}

\raggedright
\footnotesize
\textit{Notes.} Shapes are batch $\times$ heads $\times$ sequence length
$\times$ head dimension. The $\Delta$ columns report output and LSE differences
between the transformed and untransformed paths on identical inputs.
\par
\endgroup

Table~\ref{tab:app_fp4_kernel_operator_validation} reports same-input checks at
representative Wan2.1 attention shapes.

HunyuanVideo-1.5 uses the same precision kernels inside an eight-way all-to-all sequence-parallel wrapper. We verified the assigned backend at all $50\times54$ step--block positions for each of the five schedules. Each schedule produced 32 decoded videos.

\subsection{Request-level deployment check}

\begin{center}\begin{minipage}{\linewidth}\centering\small
\begin{adjustbox}{max width=\linewidth}\begin{tabular}{@{}lrrrrr@{}}\toprule
 & \multicolumn{3}{c}{Executed calls per request} & \multicolumn{2}{c}{Complete request (s)}\\
\cmidrule(lr){2-4}\cmidrule(l){5-6}
Schedule & FP4 & 8-bit & BF16 & Median & Min--max\\\midrule
FP4 anchor & 1856 & 64 & 1080 & 46.68 & 46.66--46.74 \\
TAPS-Lite & 1276 & 644 & 1080 & 52.58 & 52.56--52.67 \\
One-transition baseline & 696 & 1224 & 1080 & 58.56 & 58.54--58.61 \\
TAPS-Plus & 696 & 1224 & 1080 & 58.54 & 58.43--58.68 \\
8-bit reference & 0 & 1920 & 1080 & 65.57 & 65.48--65.63 \\
\bottomrule\end{tabular}\end{adjustbox}
\captionof{table}{Native FP4 request-level check, Wan2.1-1.3B, prompt 0 and seed 42. The 8-bit column counts the INT8-QK/FP8-PV backend. Ranges cover three complete measured requests per row.}
\label{tab:request}
\end{minipage}\end{center}

Table~\ref{tab:request} reports complete steady-state requests for Wan2.1-1.3B on NVIDIA B200 GPUs with resident weights and cached text embeddings. Timing includes 50 denoising steps, VAE decoding, post-processing, and MP4 export; each request generated 81 frames at $832\times480$. Each implementation was warmed once and measured three times on one prompt and seed. FP4 calls use native CuTe $QK^\top$ and $PV$ products with the benchmark's frozen quantile clipping; the 8-bit tier uses INT8 $QK^\top$ and FP8 $PV$.

Plus and the one-transition baseline take essentially the same time (58.54 and 58.56\,s), so schedule selection adds no request-level overhead over the contiguous baseline. The 8-bit reference takes 65.57\,s.

\section{Relation to Prior Quantization Methods}
\label{app:method-taxonomy}

\par
\noindent\begin{minipage}{\linewidth}
\centering
\footnotesize
\setlength{\tabcolsep}{3pt}
\captionof{table}{Precision or sparsity units used by representative low-bit diffusion
and attention methods.}
\label{tab:app_method_taxonomy}
\begin{adjustbox}{max width=\linewidth}\begin{tabular}{p{0.39\textwidth}p{0.53\textwidth}}
\toprule
Method family & What the method quantizes or selects \\
\midrule
Diffusion/DiT PTQ and QAT
\cite{he2023ptqd,he2023efficientdm,chen2024qdit,zhao2024viditq} &
Weights, activations, or reconstructed Linear/DiT modules. \\
Temporal/layer precision
\cite{lewandowski2026tmpdiff,zhang2026adatsq,su2026sixbitdiffusion} &
Whole-denoiser or layer precision across denoising steps. \\
Low-bit attention kernels
\cite{zhang2024sageattention,zhang2024sageattention2,zhang2025sageattention3,
zhang2026attnqat} &
Operand formats and arithmetic within attention. \\
Within-attention selection
\cite{sharratt2026thriftattention,liu2025fpsattention} &
Precision of query--key block pairs or sparsity of attention tiles. \\
TAPS & Denoising placements in which all schedulable blocks use the 8-bit attention tier. \\
\bottomrule
\end{tabular}\end{adjustbox}
\par
\end{minipage}

Table~\ref{tab:app_method_taxonomy} summarizes the precision or sparsity unit
selected by each method family.

\section{Precision moves under different preceding states}
\label{app:followup}
These experiments use native CuTe FP4 in Wan2.1-1.3B and a BF16 FlashAttention-4 reference~\cite{zadouri2026flash4}. The schedule chooses between FP4 and BF16 across denoising steps and depth groups.

\paragraph{Same move under different prefixes.}
We applied equal-cost precision moves to three starting tables on four prompt--seed inputs and compared the sign of the terminal-distance change across starting tables. Opposite signs occurred in 50/144 matched comparisons, so a move can help under one prefix and hurt under another. The ancillary data give each pair of signed changes.

\paragraph{Ranking by attention-output error.}
On a distinct panel, the reference allocation assigned BF16 to all three depth groups at the first ten steps, with the total BF16 allocation held fixed. One alternative ranked positions by a one-step attention-output error score; a second used the measured projected difference between native FP4 and BF16 attention. We evaluated the fixed schedules on six new prompts at two seeds each, with a matched BF16 trajectory. Both alternatives increased the trajectory error on all twelve inputs.

\section{Scope and Limitations}
\label{app:limitations}

All reported experiments use 50 denoising steps. Our construction panels contain 16 prompt--seed units, and the decoded panels contain 128 units for Wan2.1 and 32 units for HunyuanVideo-1.5 and each Linear backend. We report end-to-end latency but not VRAM footprint. Prior temporal and layer-wise mixed-precision methods are positioned in Section~2 and Appendix~H but are not re-run under our protocol. The propagation analysis uses a local Lipschitz condition as the stated regularity condition for the bound. The Linear-composition panels isolate the attention schedule under each backend and do not include FP4-anchor rows. On Wan, the selected first-stage placement coincides with the earliest legal placement; Section~5 reports shifted and late placements to characterize this choice.

\end{document}